\documentclass[a4paper,fleqn]{cas-dc}

\usepackage[authoryear]{natbib}
\usepackage{microtype}
\usepackage{url}
\usepackage{amssymb}
\usepackage{pifont}
\usepackage{tabularx}
\usepackage{threeparttable}
\usepackage{algorithm}
\usepackage{algpseudocode}
\hypersetup{hypertexnames=false}

\usepackage{placeins}
\ExplSyntaxOn
\bool_gset_true:N \g_stm_nologo_bool
\cs_set_protected:Npn \__first_footerline:
  { { \sffamily \small H.~Gu~et~al. \quad \textcolor{DarkSlateGrey}{LiSTAR~preprint} } }
\ExplSyntaxOff
\hypersetup{pdfcreator={LaTeX with hyperref},pdfkeywords={Liver lesion, multiphase CT, report supervision, synthetic data, LI-RADS}}

\begin{document}
\let\WriteBookmarks\relax
\def\floatpagepagefraction{1}
\def\textpagefraction{.001}
\shorttitle{LiSTAR: Liver lesion analysis and structured reporting}
\shortauthors{H. Gu et~al.}
\title[mode=title]{LiSTAR: Comprehensive Liver Lesion Analysis from Multiphase CT
through Clinical Synthesis and Report-Guided Adaptation}
\author[1]{Hanxue Gu}[orcid=0000-0003-2622-753X]
\cormark[1]
\ead{hanxue.gu@ucsf.edu}

\author[3]{Lily N. Tran}

\author[2]{Pedro R. A. S. Bassi}

\author[2]{Wenxuan Li}

\author[1,6]{Jie Bao}

\author[4]{Allison Dortilus}

\author[5]{Nick Xing}

\author[1]{Zheren Zhu}

\author[2]{Zongwei Zhou}

\author[1]{Michael A. Ohliger}

\author[1]{Xiao Wu}

\author[1]{Cheng W Hong}

\author[1]{Kang Wang}

\author[1]{Yang Yang}
\affiliation[1]{organization={Department of Radiology and Biomedical
            Imaging, University of California, San Francisco},
            city={San Francisco},
            state={CA},
            country={USA}}

\affiliation[2]{organization={Department of Computer Science,
            Johns Hopkins University},
            city={Baltimore}, state={MD}, country={USA}}
\affiliation[3]{organization={UMass Chan Medical School},
            city={Worcester}, state={MA}, country={USA}}
\affiliation[4]{organization={School of Medicine, University of South Carolina},
            city={Columbia}, state={SC}, country={USA}}
\affiliation[5]{organization={University of Illinois at Urbana-Champaign},
            city={Urbana-Champaign}, state={IL}, country={USA}}
\affiliation[6]{organization={Department of Radiology, First Affiliated
            Hospital of Soochow University},
            city={Suzhou}, country={China}}
\cortext[1]{Corresponding author}
\begin{abstract}
Cirrhosis surveillance and hepatocellular carcinoma (HCC) care require a
complete multiphase CT inventory of liver observations, where lesion count,
size, enhancement, and treatment status jointly guide surveillance, staging, and
therapy. Public detectors trained mainly on large confirmed tumors miss most
small and indeterminate findings, while exhaustively contouring multiphase
lesions does not scale. We present LiSTAR, a two-stage multiphase CT framework
that learns joint detection, segmentation, sizing, and enhancement
characterization from clinically grounded 3D synthesis and routine radiology
reports, without manual lesion labels for training. Guideline-informed four-phase
synthesis cold-starts an examination-level detector and a lesion-level
assessment network. Soft partial assignment with an unassigned state then adapts
on reports by reinforcing supported lesions, suppressing qualified background,
and protecting unresolved regions so omitted or ambiguous findings do not become
false negatives. Image-only inference outputs structured per-lesion records
linking native-space masks to Couinaud segments, diameters, and feature
probabilities. On the UCSF temporal test set and the external ZSFG test set,
LiSTAR achieves sensitivities of 91.33\% and 84.09\%, respectively, compared with
44.51\% and 43.18\% for MULLET. LiSTAR also improves detection of 10--${<}20$~mm lesions (94.2\% and 79.6\% versus 30.2\% and 30.6\%) and
pooled LR-3/4 observations (89.74\% versus 66.67\%). Diameter mean absolute
error falls from 11.84 to 8.59~mm at UCSF and from 15.05 to 7.39~mm at ZSFG.
On human-reviewed lesions, LiSTAR achieves AUROCs of 0.845 for arterial
hyperenhancement and 0.745 for washout. LiSTAR also outperforms locally fine-tuned MULLET and
semi- or report-supervised controls, remains resilient under missing phases, and
transfers frozen across four public external cohorts.
\end{abstract}


\maketitle
\makeatletter
\pdfstringdef\@pdfauthor{Hanxue Gu, Lily N. Tran, Pedro R. A. S. Bassi, Wenxuan Li, Jie Bao, Allison Dortilus, Nick Xing, Zheren Zhu, Zongwei Zhou, Michael A. Ohliger, Xiao Wu, Cheng W Hong, Kang Wang, Yang Yang}
\pdfstringdef\@pdfsubject{Liver lesion analysis and structured reporting on multiphase CT}
\makeatother
\section{Introduction}\label{sec:intro}
\begin{figure*}[t]
\centering
\includegraphics[width=\textwidth]{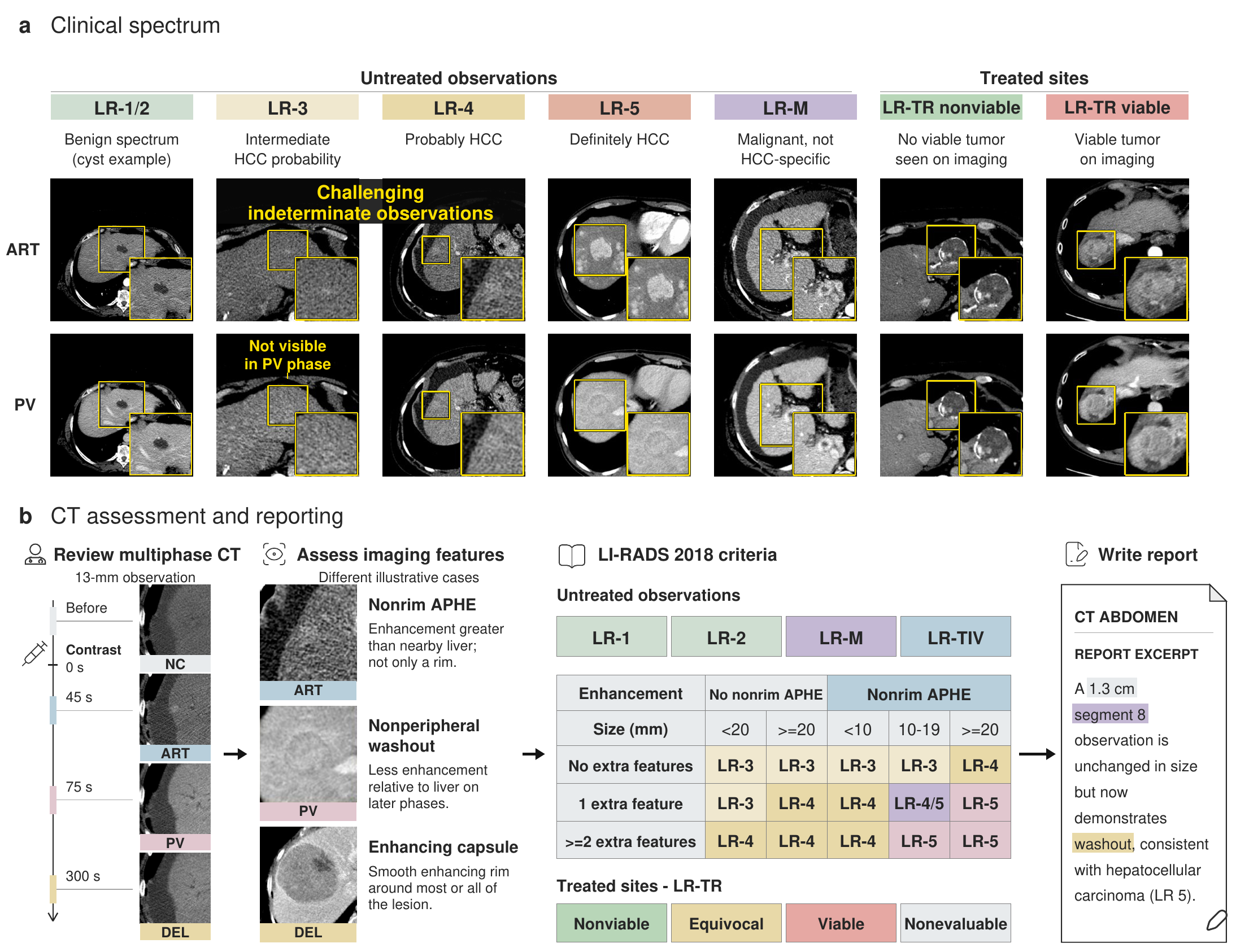}
\caption{Clinical spectrum and multiphase CT assessment criteria.
(a) Representative multiphase CT observations on arterial (ART) and portal-venous
(PV) phases, with yellow boxes and insets highlighting each target finding.
(b) Clinical LI-RADS workflow across noncontrast (NC), ART, PV, and delayed
(DEL) phases illustrated on a 13-mm observation with schematic post-injection
timing (45, 75, and 300~s), paired with the simplified LI-RADS v2018 diagnostic
guide \citep{acr2018core} and example 20-, 45-, and 88-mm observations showing
APHE, washout, and capsule. Nonrim APHE denotes arterial hyperenhancement
exceeding background liver outside a rim; washout denotes temporal attenuation
decrease relative to liver; and capsule denotes a smooth enhancing rim. For
10--19-mm observations with nonrim APHE, washout or threshold growth yields
LR-5 whereas capsule alone yields LR-4. *LR-M: probable or definite malignancy
not specific for HCC; LR-TIV: tumor in vein; LR-TR categories (nonviable,
equivocal, viable, and nonevaluable) follow v2017 treatment-response criteria
retained in v2018. Report highlights mark location (lavender), geometry (gray),
and enhancement (ochre), matching Figure~\ref{fig:report-extraction}. Display
windows are $-20$ to 180~HU ($-40$ to 200~HU for capsule).}
\label{fig:detection-gap}
\end{figure*}

Clinical decisions in patients at risk for hepatocellular carcinoma (HCC)
depend on the complete inventory of liver observations within each multiphase
CT examination. Patients with cirrhosis typically undergo surveillance every six
months, where detecting a 10--19-mm indeterminate nodule prompts
shorter-interval multiphase CT to monitor threshold growth or evolving
enhancement \citep{singal2023aasld}. Once malignancy is suspected or confirmed,
lesion count, physical diameter, multifocality, and vascular or parenchymal
enhancement govern staging and therapy selection; after locoregional treatment,
follow-up CT must separate viable residual tumor from nonviable treated
cavities while screening the remaining liver for new foci
\citep{singal2023aasld,acr2018liradsreporting}. Because benign cysts or
hemangiomas, indeterminate nodules, untreated tumors, and post-treatment
cavities routinely coexist in the same cirrhotic liver
(Figure~\ref{fig:detection-gap}a), missing subtle small nodules or misjudging a
treated site directly alters clinical follow-up and treatment eligibility.

The Liver Imaging Reporting and Data System (LI-RADS) standardizes this
spectrum through distinct criteria for untreated observations and
post-treatment viability \citep{acr2018core,acr2018liradsreporting}
(Figure~\ref{fig:detection-gap}b). On liver CT, spatial localization and
multiphase clinical characterization depend directly on one another: a
segmentation mask without cross-phase arterial hyperenhancement (APHE),
washout, capsule appearance, and treatment status cannot distinguish a benign
cyst, an indeterminate surveillance nodule, a definite HCC, or an ablated
cavity, whereas clinical features cannot be graded across an examination unless
every candidate lesion is first discovered and sized across contrast phases
where conspicuity shifts markedly \citep{liu2023cirrhosis,kim2015mimics}.
Comprehensive liver CT analysis therefore requires unifying whole-examination
detection, volumetric segmentation, physical sizing, and per-lesion structured
reporting within a single model.

Neither existing public datasets nor off-the-shelf models can deliver this
capability (Table~\ref{tab:clinical-scope}). Public CT cohorts such as LiTS,
WAW-TACE, HCC-TACE-Seg, and MCT-LTDiag either provide single-phase scans or
curate predominantly confirmed, $>1$-cm diagnostic and pre-procedural index
tumors while omitting subtle indeterminate nodules, treated cavities,
unannotated secondary foci, and per-lesion LI-RADS feature labels
\citep{bilic2023lits,waw2024,moawad2023hcctace,wu2026mct}. Released models
inherit both limitations: single-phase and pan-tumor segmenters
\citep{antonelli2022msd,liu2023universal,chen2024difftumor,pancancerseg2026,lei2026pasta,nicoli2025liverlesions}
are physically blind to arterial-only foci and temporal washout, whereas
multiphase tumor detectors and segmenters such as MULLET
\citep{wu2023mullet,sun2026mullet} and LiLNet \citep{lilnet2024} reflect
curated large-tumor training bias, missing most sub-2-cm clinical observations
and predicting no LI-RADS enhancement or treatment attributes. Dedicated
LI-RADS feature classifiers, meanwhile, operate only on pre-localized crops or
supplied masks \citep{sarfati2025features}.

Directly training or fine-tuning a model on local hospital data via manual
supervision hits an immediate annotation bottleneck: contouring subtle
multiphase nodules and treated cavities across four phases while labeling
per-lesion enhancement features across thousands of cirrhotic scans is
prohibitive. Adapting on a realistic small manual cohort (such as 166 manually contoured lesion regions across
50 local examinations) under-covers small and heterogeneous findings, either
overfitting pretrained multiphase detectors or leaving sensitivity low even when
scaled across 1,000 hospital scans via unlabeled semi-supervised consistency or
seed-dependent regional report losses such as R-Super
\citep{rsuper2025,ge2026msrsuper}. Archival multiphase CT paired
with routine radiology reports provides scalable supervision covering the
routine clinical case mix, as clinical reports already record Couinaud segment,
diameter, enhancement kinetics, and treatment status as part of routine care
\citep{acr2018liradsreporting}.

Yet routine reports are incomplete clinical narratives without voxel
coordinates, creating two coupled learning obstacles. First, reports omit,
skew, or hedge both lesions and attributes: radiologists detail dominant tumors
individually while grouping smaller benign or indeterminate foci as ``scattered
lesions'' or leaving a secondary 12-mm nodule unmentioned
\citep{acr2018liradsreporting}, and enhancement attributes are documented
asymmetrically, with arterial hyperenhancement noted mainly when positive while
washout or capsule appearance is frequently unstated or hedged when absent or
equivocal. Treating unmentioned parenchyma or omitted
fields as negative ground truth assigns contradictory supervision to identical
findings and suppresses small-lesion recall. Second, item-to-image
correspondence is ambiguous and reader-variable: multiple nodules of
comparable size and short through-plane vessel segments whose continuity is
obscured by slice thickness or noise frequently coexist within the same
Couinaud segment alongside substantial interreader variability in diameter
measurements and subjective washout or capsule calls
\citep{mcerlean2013variability,ehman2016lirads,hong2023interreader}, so coarse
count or segment-and-size constraints risk forcing noisy or discordant report
labels onto vessels or competing lesions.

\begin{figure*}[t]
\centering
\includegraphics[width=\textwidth]{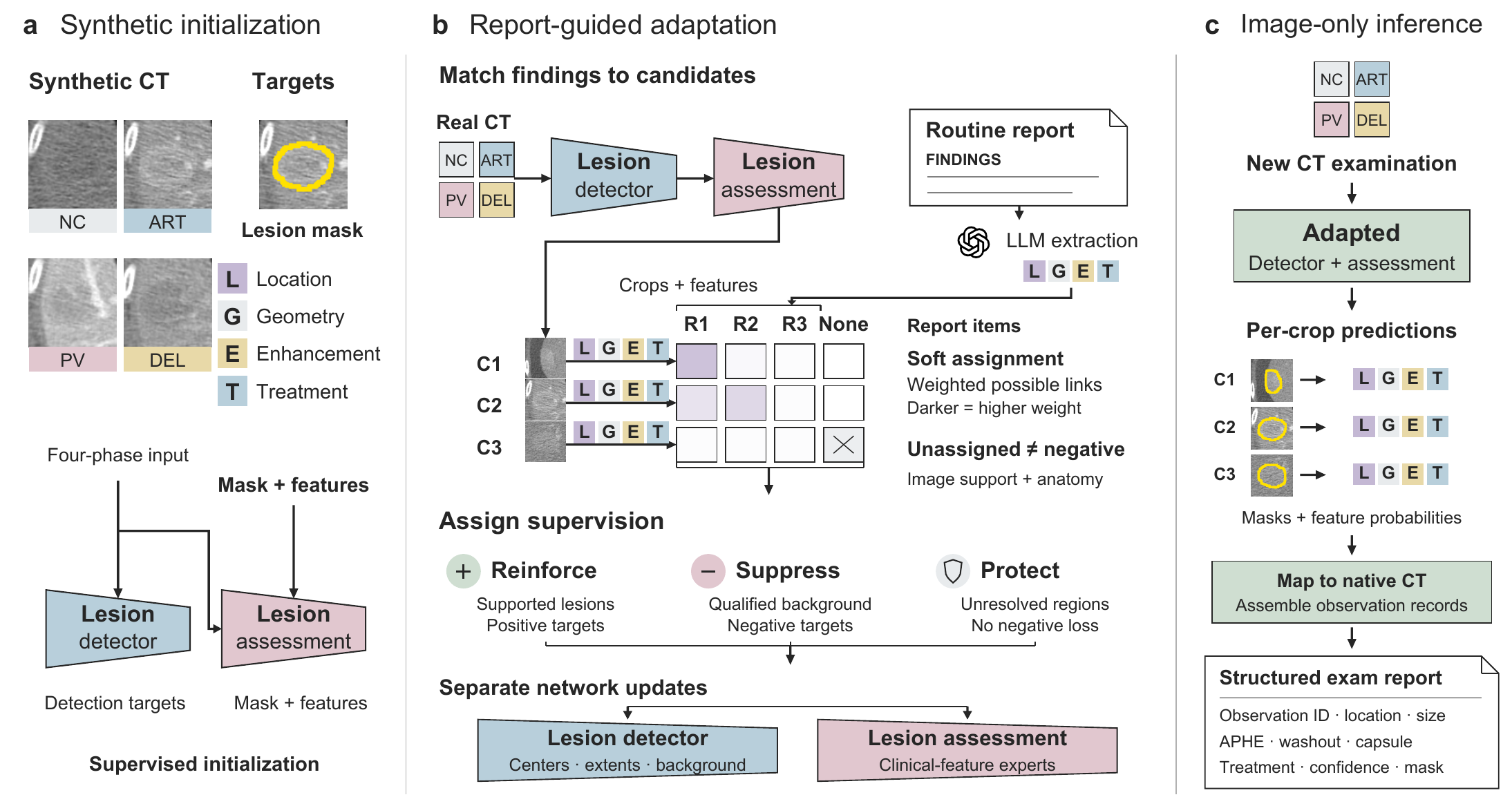}
\caption{Overview of LiSTAR training and image-only inference.
(a) Cold-start initialization trains the lesion detector and assessment network
on four-phase synthetic CT paired with exact construction masks (yellow
contour) and clinical attributes.
(b) During real-data adaptation, candidate detections and predicted attributes
$z=(s,g,e,t)$ (badges $(L,G,E,T)$: location, geometry, enhancement, and
treatment) are matched against parsed report items via soft partial
correspondence, including an explicit unassigned state (\textit{None}). Darker
matrix cells indicate higher assignment weight, driving three selective
supervision actions: reinforcing supported lesions, suppressing qualified
background, and protecting unresolved regions during separate fixed-target
updates of the detector and assessment network alongside synthetic replay.
(c) Image-only inference maps candidate masks and clinical-feature probabilities
back to native CT coordinates and assembles one structured observation record
per retained finding.}
\label{fig:learning-workflow}
\end{figure*}

Clinically grounded multiphase synthesis and selective report adaptation
resolve these two obstacles together because each supplies what the other
lacks. Routine reports capture real parenchymal diversity at scale but lack the
voxel coordinates and initial feature predictors needed to ground text items
onto image instances; label-free procedural synthesis
\citep{hu2023synthetictumors} supplies exact 3D masks and controllable labels
at zero annotation cost, yet faces a synthetic-to-real appearance ceiling on
cirrhotic CT. We introduce LiSTAR to couple both sources through a shared
clinical attribute space of location, geometry, enhancement, and treatment
(Figure~\ref{fig:learning-workflow}). First, guideline-informed, vision--language
model (VLM)-refined 3D multiphase synthesis cold-starts an examination-level
MedNeXt-B lesion detector and a high-resolution lesion-level assessment network
across untreated and treated phenotypes without manual seed masks
(Figure~\ref{fig:learning-workflow}a), providing the candidate proposals and
attribute predictions required to match real report descriptions. Second, across
1,000 report-paired University of California, San Francisco (UCSF) examinations
(2013--2023), comparing the assessment network's predicted attributes against
parsed report items yields a soft partial assignment with an explicit unassigned
state, driving bidirectional verification, missed-lesion recovery, and
three-regime selective supervision that reinforces supported lesions, suppresses
qualified background, and protects unresolved regions from negative gradients
(Figure~\ref{fig:learning-workflow}b). At inference, the detector and
assessment network operate on CT images alone to assemble native-space masks,
Couinaud segments, axial diameters, and clinical-feature probabilities into
structured observation records (Figure~\ref{fig:learning-workflow}c).

After training and clinical expert selection on 2013--2023 UCSF examinations, we evaluate lesion-level detection and
segmentation on a temporally held-out post-2023 UCSF internal test cohort (50
examinations from 2024--2025; 173 lesions $\geq 10$~mm) and an independent
external hospital cohort from Zuckerberg San Francisco General Hospital (ZSFG;
25 examinations, 88 lesions $\geq 10$~mm). LiSTAR outperforms seven released
models and five locally trained controls on both tests, achieving 91.33\%
sensitivity on post-2023 UCSF and 84.09\% on external ZSFG (at 2.34 and 3.12
false positives per examination) versus 44.51\% and 43.18\% for MULLET. Gains
are pronounced on small 10--$<20$-mm lesions (94.2\% and 79.6\% sensitivity, where
all baselines in Figure~\ref{fig:cohort-results}a fall below 31\%) and category-linked
indeterminate LR-3/4 observations (89.74\% versus 66.67\% for MULLET), while
discriminating arterial hyperenhancement (0.845 AUROC) and washout (0.745
AUROC) on human-reviewed untreated lesions without manual feature labels for training.
Matched false-positive comparisons across both cohorts isolate strong
cold-start transfer from clinical synthesis and consistent recall gains from
selective report adaptation, while frozen-model evaluation across four
additional public external cohorts (517 MCT-LTDiag, 70 HCC-TACE-Seg, 150
WAW-TACE, and 75 TriALS examinations) demonstrates generalization across tumor
diagnoses, underlying liver diseases, contrast-limited acquisitions, and
lesion sizes.

Our main contributions are fourfold:
\begin{itemize}
\item \textbf{Clinically grounded multiphase synthesis.}
Shared 3D lesion geometry coupled with guideline-informed, VLM-refined phase
rendering generates paired volumetric masks and clinical labels across
untreated and treated phenotypes, cold-starting detection, segmentation, and
feature prediction without manual real-lesion training annotations.
\item \textbf{Noise-aware report supervision via partial correspondence.}
LiSTAR resolves multi-attribute soft partial assignment with an explicit
unassigned state, handles unreported lesions, hedged features, and measurement
variability through protected unresolved regions and tolerant size intervals,
and couples bidirectional verification with missed-lesion recovery.
\item \textbf{Autonomous image-only structured reporting.}
At inference, LiSTAR maps whole-examination multiphase CT directly to
per-observation structured records linking native-space masks to Couinaud
segments, physical axial diameters, treatment status, and enhancement
probabilities without text prompts or manual crops.
\item \textbf{Temporal internal and multi-cohort external validation.}
Evaluations across a post-2023 internal temporal test cohort, an independent
external hospital cohort (ZSFG), and four public external CT cohorts establish
large gains in overall, small-lesion, and indeterminate LR-3/4 sensitivity,
quantitative diameter accuracy, and frozen-model transfer across primary liver
cancers, metastases, benign lesions, and chronic liver diseases.
\end{itemize}

\section{Related Work}\label{sec:related}
\subsection{Multiphase liver lesion analysis}
Automated liver analysis spans whole-examination lesion discovery, target-crop
feature grading, and general-purpose CT foundation models, each trading off
spatial autonomy against clinical granularity (Table~\ref{tab:clinical-scope}).
Whole-examination multiphase CT systems such as MULLET
\citep{wu2023mullet,sun2026mullet}, LiLNet \citep{lilnet2024}, and multistage
or foundation-guided segmenters \citep{albattal2024multistage,jiang2026foundation},
alongside single-phase clinical tumor detectors such as SALSA
\citep{balaguer2025salsa}, localize focal masses directly from full volumes, yet
supervise models with dense manual masks or boxes and output coarse tumor
regions or histologic and benign-versus-malignant classes without per-lesion
enhancement features or structured records. Dedicated LI-RADS grading networks
predict major enhancement features and risk categories on CT or MRI
\citep{wu2020liradsgrading,yamashita2020lirads,sarfati2025features} or estimate
MRI risk maps \citep{wang2023automatinglirads,stollmayer2025lirads}, but CT
feature graders require pre-delineated lesion masks and radiologist feature
labels. Generalist and promptable 3D models face complementary constraints:
interactive or vocabulary-prompted segmenters such as Universal Model
\citep{liu2023universal}, SegVol \citep{du2024segvol}, VISTA3D
\citep{he2024vista3d}, SAT \citep{zhao2025sat}, LesionLocator
\citep{rokuss2025lesionlocator}, and VoxTell \citep{rokuss2026voxtell} require
user-supplied clicks, boxes, or text prompts at inference, while PASTA predicts
pan-tumor masks and structured attributes on single-phase CT using annotated
real and synthetic cohorts \citep{lei2026pasta}.

Recent multiphase CT datasets broaden benchmark evaluation beyond single-phase
LiTS \citep{bilic2023lits} and pre-procedural HCC cohorts
\citep{waw2024,moawad2023hcctace}: TriALS benchmarks lesion segmentation under
contrast-limited acquisitions \citep{elbatel2026trials}, MCT-LTDiag pairs
four-phase masks with five diagnostic subtypes while excluding subcentimeter and
ill-defined lesions \citep{wu2026mct}. AMPLIFAI evaluates target-conditioned
LI-RADS assessment using supplied lesion masks, with access-controlled training
and validation data and a private test set \citep{kulkarni2026amplifai}. LiSTAR unifies whole-examination discovery and
lesion-level LI-RADS characterization in one autonomous multiphase CT pipeline
without manual real-lesion training labels.

\begin{table*}[tb]
\centering\small
\caption{Clinical scope, output tasks, and manual real-lesion training requirements across representative liver CT datasets and methods.
LiSTAR is the only framework unifying whole-examination detection, volumetric segmentation, clinical assessment, and structured observation reporting across benign lesions, indeterminate surveillance observations (LR-3/4), HCC, and post-treatment sites while requiring \textbf{zero manual real-lesion training annotations} (learning solely from procedural synthesis and routine reports).
\textcolor[HTML]{236B48}{\ding{52}}: documented coverage; \textcolor[HTML]{9AA1AA}{\textendash}: not separately reported; \textcolor[HTML]{9E3F4E}{Required} / None: manual real-lesion training annotations needed or not needed; N/A: dataset rows (details in Appendix~\ref{app:scope-details}).}
\label{tab:clinical-scope}
\definecolor{listarHdrBg}{HTML}{F0F4F8}
\definecolor{listarGrpBg}{HTML}{F7F8FA}
\definecolor{listarRowBg}{HTML}{E2F0E8}
\definecolor{listarHero}{HTML}{165336}
\definecolor{listarYes}{HTML}{236B48}
\definecolor{listarNo}{HTML}{B4BAC2}
\definecolor{listarMulti}{HTML}{2B4C65}
\definecolor{listarSingle}{HTML}{767D86}
\definecolor{listarReq}{HTML}{9E3F4E}
\definecolor{listarGrpTxt}{HTML}{334150}
\begingroup
\setlength{\tabcolsep}{3.3pt}
\renewcommand{\arraystretch}{1.22}
\newcommand{\scopeyes}{\textcolor{listarYes}{\ding{52}}}
\newcommand{\scopehero}{\textcolor{listarHero}{\ding{52}}}
\newcommand{\scopenr}{\textcolor{listarNo}{\rule[0.48ex]{0.55em}{0.7pt}}}
\newcommand{\phmulti}{\textcolor{listarMulti}{\textbf{Multi}}}
\newcommand{\phsingle}{\textcolor{listarSingle}{Single}}
\newcommand{\lblreq}{\textcolor{listarReq}{Required}}
\newcommand{\lblzero}{\textcolor{listarSingle}{None}}
\newcommand{\lblna}{\textcolor{listarNo}{N/A}}
\newcommand{\lblhero}{\textcolor{listarHero}{\textbf{None (0)}}}
\begin{tabularx}{\textwidth}{>{\raggedright\arraybackslash}X*{11}{c}}
\toprule
& & \multicolumn{4}{c}{\textbf{Clinical scope}}
& \multicolumn{4}{c}{\textbf{Output tasks}}
& \multicolumn{2}{c}{\shortstack{\textbf{Manual real-lesion}\\\textbf{training labels}}}\\
\cmidrule(lr){3-6}\cmidrule(lr){7-10}\cmidrule(lr){11-12}
\rowcolor{listarHdrBg}
\textbf{Dataset or method}
& \shortstack{\textbf{CT}\\\textbf{phases}}
& \textbf{Benign}
& \textbf{LR-3/4}
& \textbf{HCC}
& \textbf{Treated}
& \textbf{Detection}
& \textbf{Seg.}
& \shortstack{\textbf{Clinical}\\\textbf{assessment}}
& \shortstack{\textbf{Structured}\\\textbf{report}}
& \shortstack{\textbf{Masks /}\\\textbf{boxes}}
& \shortstack{\textbf{Feature}\\\textbf{labels}}\\
\midrule
\rowcolor{listarGrpBg}
\multicolumn{12}{l}{\textcolor{listarGrpTxt}{\textbf{\textit{Public liver CT datasets}}}}\\
LiTS~\citeyearpar{bilic2023lits}
& \phsingle
& \scopenr & \scopenr & \scopeyes & \scopenr & \scopeyes & \scopeyes & \scopenr & \scopenr & \lblna & \lblna\\
WAW-TACE~\citeyearpar{waw2024}
& \phmulti
& \scopenr & \scopenr & \scopeyes & \scopenr & \scopeyes & \scopeyes & \scopenr & \scopenr & \lblna & \lblna\\
HCC-TACE-Seg~\citeyearpar{moawad2023hcctace}
& \phmulti
& \scopenr & \scopenr & \scopeyes & \scopeyes & \scopeyes & \scopeyes & \scopenr & \scopenr & \lblna & \lblna\\
MCT-LTDiag~\citeyearpar{wu2026mct}
& \phmulti
& \scopeyes & \scopenr & \scopeyes & \scopenr & \scopeyes & \scopeyes & \scopeyes & \scopenr & \lblna & \lblna\\
TriALS~\citeyearpar{elbatel2026trials}
& \phmulti
& \scopeyes & \scopenr & \scopeyes & \scopenr & \scopeyes & \scopeyes & \scopenr & \scopenr & \lblna & \lblna\\
\addlinespace[1.5pt]
\rowcolor{listarGrpBg}
\multicolumn{12}{l}{\textcolor{listarGrpTxt}{\textbf{\textit{Liver-focused CT methods}}}}\\
MULLET~\citeyearpar{sun2026mullet}
& \phmulti
& \scopeyes & \scopenr & \scopeyes & \scopenr & \scopeyes & \scopeyes & \scopeyes & \scopenr & \lblreq & \lblzero\\
LiLNet~\citeyearpar{lilnet2024}
& \phmulti
& \scopeyes & \scopenr & \scopeyes & \scopenr & \scopeyes & \scopenr & \scopeyes & \scopenr & \lblreq & \lblzero\\
DLF+HF~\citeyearpar{sarfati2025features}
& \phmulti
& \scopenr & \scopenr & \scopeyes & \scopenr & \scopenr & \scopenr & \scopeyes & \scopenr & \lblreq & \lblreq\\
FM-guided SSL~\citeyearpar{jiang2026foundation}
& \phsingle
& \scopenr & \scopenr & \scopeyes & \scopenr & \scopenr & \scopeyes & \scopenr & \scopenr & \lblreq & \lblzero\\
\addlinespace[1.5pt]
\rowcolor{listarGrpBg}
\multicolumn{12}{l}{\textcolor{listarGrpTxt}{\textbf{\textit{Synthetic, report-supervised, and generalist 3D models}}}}\\
DiffTumor~\citeyearpar{chen2024difftumor}
& \phsingle
& \scopenr & \scopenr & \scopeyes & \scopenr & \scopenr & \scopeyes & \scopenr & \scopenr & \lblreq & \lblzero\\
R-Super~\citeyearpar{bassi2026reportsupervision}
& \phsingle
& \scopeyes & \scopenr & \scopeyes & \scopenr & \scopeyes & \scopeyes & \scopenr & \scopenr & \lblreq & \lblzero\\
PASTA~\citeyearpar{lei2026pasta}
& \phsingle
& \scopeyes & \scopenr & \scopenr & \scopenr & \scopenr & \scopeyes & \scopeyes & \scopeyes & \lblreq & \lblreq\\
VoxTell~\citeyearpar{rokuss2026voxtell}
& \phsingle
& \scopeyes & \scopenr & \scopeyes & \scopenr & \scopenr & \scopeyes & \scopenr & \scopenr & \lblreq & \lblzero\\
\midrule
\rowcolor{listarRowBg}
\textcolor{listarHero}{\textbf{LiSTAR (ours)}}
& \textcolor{listarHero}{\textbf{Multi}}
& \scopehero & \scopehero & \scopehero & \scopehero & \scopehero & \scopehero & \scopehero & \scopehero & \lblhero & \lblhero\\
\bottomrule
\end{tabularx}
\endgroup
\end{table*}

\subsection{Synthetic spatial and clinical supervision}
Domain-randomized synthesis such as SynthSeg demonstrated that analytic 3D
shape and intensity priors can train contrast-robust anatomical segmenters
without target-domain labels \citep{billot2023synthseg}, motivating synthetic
tumor generation through either data-driven or procedural designs.
Learning-based generators such as DiffTumor \citep{chen2024difftumor} and
FreeTumor \citep{wu2025freetumor} train diffusion or generative models on
manually contoured real tumors to synthesize realistic textures, inheriting a
dependency on annotated seed cohorts, whereas PASTA pairs single-phase
synthetic tumors with structured text for pretraining alongside annotated
downstream datasets \citep{lei2026pasta}. In contrast, procedural and
cellular-automata generators such as SyntheticTumors
\citep{hu2023synthetictumors} and Pixel2Cancer \citep{lai2024pixel2cancer}
embed analytic 3D shapes or simulated growth trajectories into healthy CT with
exact geometry-derived masks and zero manual tumor labels, yet model
single-phase attenuation rather than coordinated multiphase wash-in/washout
kinetics, enhancing capsules, or post-treatment morphology. LiSTAR extends
label-free procedural generation to four-phase liver CT by coupling a shared 3D
lesion and viable-subregion geometry with guideline-informed phase rendering
and iterative VLM perceptual refinement, producing paired volumetric masks and
structured clinical labels that transfer directly to real CT.

\subsection{Learning from lesion descriptions in reports}
Prior weakly supervised methods use radiology reports or incomplete labels
either for scan-level representation alignment or as coarse regional constraints
on segmentation masks. Volumetric CT vision--language models such as CT-CLIP
\citep{hamamci2026ctclip} and Merlin \citep{blankemeier2026merlin} align global
3D scan and report embeddings for classification and retrieval without
supervising lesion-instance boundaries, while weak spatial regularizers learn
from Couinaud-segment labels \citep{lyu2022couinaud}, regression activation
maps \citep{xie2023dram}, or positive--unlabeled and incomplete-annotation
mining \citep{xu2020boxsup,cai2020lesionharvester,lejeune2021pu,shi2021marginal}.
To exploit narrative lesion descriptions directly, report-supervised segmenters
such as R-Super \citep{rsuper2025,bassi2026reportsupervision} and MS-RSuper
\citep{ge2026msrsuper} augment manually contoured seed sets with aggregate
anatomical priors: Ball Loss pools foreground probability inside a reported
organ or segment according to documented lesion count and volume
\citep{rsuper2025,bassi2026reportsupervision}, and MS-RSuper adds
uncertainty-weighted substructure and partial-count constraints
\citep{ge2026msrsuper}. Despite reducing manual contouring, these frameworks
share three restrictive assumptions: they rely on manually contoured real-lesion
seed cohorts for initialization, enforce region-wide count or size totals
without resolving instance-to-entity identity, and treat extracted report
constraints as complete spatial ground truth to supervise segmentation masks
alone.

LiSTAR departs from prior report supervision across four coupled dimensions.
First, LiSTAR formulates supervision as joint set-to-set correspondence between
parsed report items and 3D image candidates over shared spatial and multiphase
clinical attributes, initialized from multiphase synthesis with zero manual
seed masks. Second, LiSTAR explicitly models three forms of clinical report
noise: unreported or grouped secondary lesions (handled via three-regime
selective supervision that protects unresolved regions), missing or hedged
clinical attributes (kept as neutral unknown states with zero feature loss),
and imprecise diameters or discordant descriptions (handled through an explicit
unassigned state, confidence-weighted targets, conflict abstention, and
tolerant size intervals). Third, correspondence is bidirectional: image-level
lesion credibility gates spatial supervision so noisy text cannot reinforce
normal tissue, while unmatched report items trigger targeted assessment-network
search within the reported anatomy to recover subtle or treated lesions missed
by the synthetic detector. Fourth, matched items provide dual supervision for
both 3D localization in the lesion detector and six decoupled clinical-feature
experts in the assessment network, anchored by logit-drift regularization and
synthetic replay to support image-only structured reporting at inference. We
found no prior report-supervised framework that jointly resolves
multi-attribute instance correspondence, models lesion, feature, and
measurement noise in routine reports, and transfers both spatial and clinical
supervision without manual seed annotations.
\section{Method}
\label{sec:method}
\subsection{Clinical representation and learning overview}
\label{sec:method-overview}
LiSTAR unifies whole-examination lesion discovery, volumetric segmentation, and
per-lesion structured reporting within a two-stage multiphase CT architecture.
Let $X_i=\{X_i^p\}_{p\in\mathcal P_i}$ denote examination $i$ across its
acquired contrast phases
$\mathcal P_i\subseteq\{\mathrm{NC},\mathrm{ART},\mathrm{PV},\mathrm{DEL}\}$
(noncontrast, arterial, portal-venous, and delayed). Available phases are
registered to the native arterial ($\mathrm{ART}$) frame and accompanied by a
phase-presence vector $\pi_i\in\{0,1\}^4$ and field-of-view support masks
$V_i^p$, so incomplete phase subsets can be processed without channel
duplication (registration and anatomical preprocessing in
Appendix~\ref{app:method-implementation}). Off-the-shelf anatomical
segmentations supply whole-liver, Couinaud-segment, and hepatic-vessel masks
only (never lesion masks), shared identically with local controls. During
real-data adaptation, each training scan is paired with structured report items
$R_i=\{r_{ij}\}_{j=1}^{m_i}$ extracted offline from its routine radiology
report.

Every synthetic lesion, parsed report item, and image candidate is represented
in a shared single-examination clinical attribute space $z=(s,g,e,t)$
comprising location $s$ (Couinaud segment), geometry $g$ (physical axial
diameter and morphology), enhancement $e$ (APHE, washout, and capsule), and
treatment $t$ (untreated versus post-treatment status), corresponding to badges
$(L,G,E,T)$ in Figure~\ref{fig:learning-workflow} (prior-scan threshold growth,
which requires longitudinal comparison and is among the least frequently
documented major features in routine reports, is not modeled). Compatibility matching evaluates axial size
within $g$ and the individual enhancement fields within $e$. Each attribute
carries an explicit boolean support mask so omitted, hedged, or conflicting
report fields remain unknown rather than defaulting to negative labels.
Representing synthetic targets, clinical text, and model predictions in the same
attribute space $z$ couples synthesis, report matching, and structured
inference: (1) it parameterizes procedural four-phase lesion synthesis for
cold-start initialization, (2) it measures multi-attribute compatibility between
report items and 3D image candidates on real scans, and (3) it defines the
clinical outputs assembled into structured observation records at image-only
inference.

Training proceeds in two stages that separate voxel-boundary learning from
noisy report adaptation (Figure~\ref{fig:learning-workflow}a--b). First,
clinically grounded synthetic examinations initialize an examination-level
lesion detector (proposing 3D candidate boxes) and a lesion-level assessment
network (predicting dense segmentation masks and six clinical attributes) with
zero manual real-lesion annotations. Second, because routine reports specify
observation existence, approximate diameter, and clinical features without
supplying voxel contours, LiSTAR freezes the shared image backbone and
synthetic segmentation expert to preserve exact geometry-derived boundaries,
matches report items $r_{ij}$ to frozen candidate predictions $\{c_{ik}\}$
through $z$, and partitions each real scan into supported lesions
(\textit{Reinforce}), unresolved regions (\textit{Protect}), and qualified
background (\textit{Suppress}). Fixed supervision targets constructed
from this partition then adapt the clinical-feature experts and the lesion
detector separately alongside synthetic replay. At inference, predictions are
mapped back to native CT coordinates to emit structured observation records
from CT images alone
(Figure~\ref{fig:learning-workflow}c; Appendix~\ref{app:method-implementation}).

\subsection{Clinically grounded multiphase synthesis}
\label{sec:method-synth}
Single-phase procedural generators \citep{hu2023synthetictumors,lai2024pixel2cancer}
provide exact masks without manual tumor labels but omit cross-phase wash-in and
washout dynamics, whereas diffusion generators \citep{chen2024difftumor,wu2025freetumor}
require manually contoured real tumor cohorts. To cold-start both networks
with zero manual real-lesion labels, we construct four-phase synthetic
examinations around three design principles:

\textbf{Shared 3D lesion and subregion geometry:}
Host scans are sampled from multiphase examinations without active LI-RADS
observations, restricting synthetic insertions to unaffected liver parenchyma
while preserving any preexisting benign foci or treated sites. Given a sampled
clinical specification $z=(s,g,e,t)$, procedural deformation constructs a
single three-dimensional lesion mask $M_{\mathrm{lesion}}$ with a nested viable
subregion $M_{\mathrm{viable}}\subseteq M_{\mathrm{lesion}}$ shared across all
contrast phases, paired with known inserted vessel and parenchyma negative
supports so unannotated host tissue is never treated as exhaustively negative.
Sharing one 3D geometry guarantees exact cross-phase spatial alignment while
allowing lesion conspicuity to vary naturally across phases.

\textbf{Guideline-informed four-phase kinetics:}
Following LI-RADS v2018 criteria \citep{acr2018core}, phase-indexed rendering
rules modulate focal attenuation and internal texture relative to surrounding
host parenchyma across $\mathcal P_i$, synthesizing rim or nonrim arterial-phase
hyperenhancement (APHE) on $\mathrm{ART}$, portal-venous and delayed washout
and smooth enhancing capsule rims across $\mathrm{PV}$ and $\mathrm{DEL}$, and
nonviable or partially viable post-treatment cavity morphology.

\begin{figure}[pos=!htbp]
\centering
\includegraphics[width=\columnwidth]{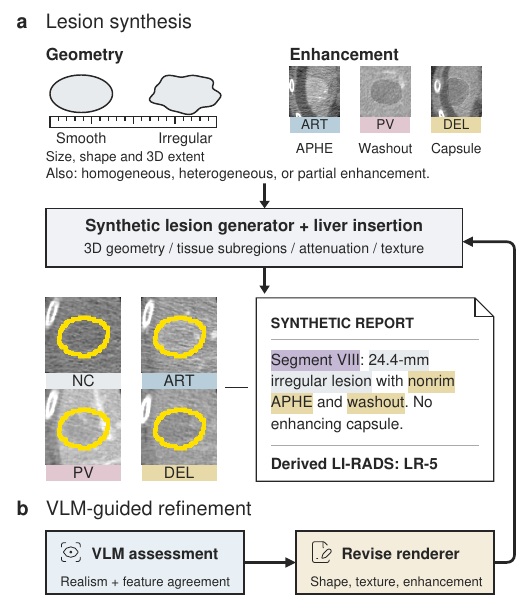}
\caption{Clinically grounded lesion synthesis and VLM-guided generator refinement.
(a) Procedural 3D geometry controls and representative synthetic crops
expressing APHE, washout, and capsule, alongside homogeneous, heterogeneous,
and partial enhancement patterns, inserted into unaffected liver parenchyma.
(b) Iterative VLM visual review during renderer development critiques boundary
realism, internal texture, and cross-phase enhancement fidelity across NC, ART,
PV, and DEL phases. Yellow contours denote exact construction masks, paired
with structured attributes and LI-RADS v2018 categories derived from the
generation specification.}
\label{fig:synthesis-refinement}
\end{figure}

\textbf{Offline VLM-guided generator refinement:}
During generator development, a vision--language model audited rendered
four-phase crops for boundary realism, internal texture, and cross-phase
adherence to the requested specification $z$
(Figure~\ref{fig:synthesis-refinement}). Critique feedback guided adjustments
to procedural shape, texture, and attenuation rules prior to regeneration.
Because this audit refines renderer rules offline, all training masks
$M_{\mathrm{lesion}}$ and attribute labels remain defined strictly by exact
construction geometry (Appendix~\ref{app:synthesis-details}).

\subsection{Two-stage multiphase architecture and decoupled experts}
\label{sec:image-models}
Both stages share a four-phase feature extractor: phase-specific stems feed a
shared-weight 3D MedNeXt-B encoder--decoder whose output features are masked by
$V_i^p$ to zero out unsupported regions
(Figure~\ref{fig:stageab-architecture}; network widths, crop sizes, and
adapter dimensions in Appendix~\ref{app:image-views}).

\begin{figure*}[t]
\centering
\includegraphics[width=\textwidth]{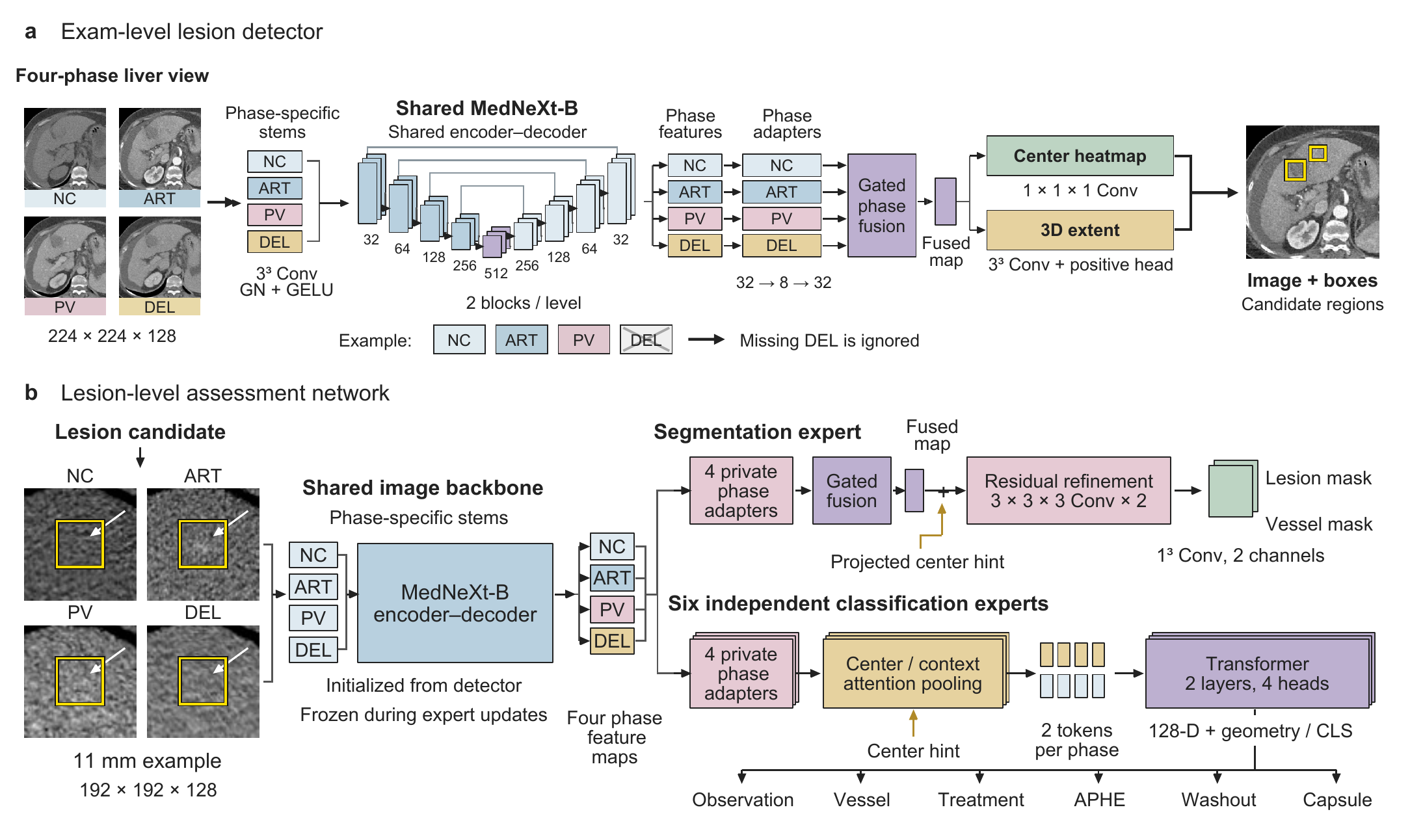}
\caption{LiSTAR two-stage multiphase network architecture.
\textbf{(a)} Whole-liver four-phase inputs (NC, ART, PV, and DEL) pass through phase-specific stems, a shared-weight MedNeXt-B encoder--decoder (channel widths shown below), phase adapters, and availability-masked gated phase fusion; center-heatmap and 3D-extent heads predict candidate boxes decoded in native CT coordinates, with phase-presence and field-of-view masks excluding missing image support.
\textbf{(b)} High-resolution candidate-centered four-phase crops enter the lesion-level assessment network, initialized from the detector. A private segmentation expert predicts lesion and vessel masks via gated fusion and residual refinement, while six independent classification experts apply center/context attention pooling (two tokens per phase) and a Transformer to predict observation, vessel, treatment, APHE, washout, and capsule with the shared image backbone frozen during expert updates. Illustrative liver-view and crop inputs depict candidate routing across stages. GN, group normalization; CLS, classification token.}
\label{fig:stageab-architecture}
\end{figure*}

\textbf{Examination-level lesion detector with gated phase fusion:}
The lesion detector searches an automatically localized four-phase liver view
of the examination (Figure~\ref{fig:stageab-architecture}a). Phase adapters
produce phase-adapted spatial maps $\tilde F_i^p$, which are combined into a
fused map via availability-masked gated phase fusion:
\begin{equation}
F_i^{\mathrm{det}}=\sum_{p\in\mathcal P_i} w_{i,p}\,\tilde F_i^p,
\qquad
w_{i,p}=\frac{\pi_{i,p}\exp(u_{i,p})}{\sum_{q\in\mathcal P_i}\pi_{i,q}\exp(u_{i,q})},
\label{eq:gated-fusion}
\end{equation}
\noindent where gating logits $u_i$ are predicted from spatially pooled phase
descriptors concatenated with $\pi_i$. Masking absent phases ($\pi_{i,p}=0$)
redistributes fusion weights cleanly across acquired phases without zero-fill
feature distortion. From $F_i^{\mathrm{det}}$, a center-heatmap head predicts
voxel-wise detection probability $p_{\mathrm{det}}=\sigma(\ell_v)$ and a
3D-extent head predicts candidate bounding boxes in native physical
coordinates, followed by anatomical filtering and spatial deduplication.

\textbf{Lesion-level assessment network with center/context attention pooling:}
For each candidate region, the assessment network extracts a high-resolution
four-phase physical crop centered on the predicted box and scaled to its
estimated diameter, paired with a spatial center hint
(Figure~\ref{fig:stageab-architecture}b). Its shared image backbone is
initialized from the synthetic detector, refined on exact synthetic masks, and
frozen during expert updates so all seven downstream experts maintain strictly
disjoint parameter ownership:
\begin{itemize}
\item \textit{Segmentation expert:} Private phase adapters and gated fusion
(Eq.~\ref{eq:gated-fusion}) combine the four-phase crop features with a
projected center hint to predict the lesion mask ($p_{\mathrm{mask}}$) and
vessel mask.
\item \textit{Six independent classification experts:} Six private clinical-feature
experts predict binary logits for observation (presence), vessel, treatment,
APHE, washout, and capsule. Within each acquired phase, each expert extracts
one proposal-centered lesion token and one surrounding-parenchyma context token
(restricted to intrahepatic support), directly modeling radiological
lesion-to-liver contrast across phases. Available tokens join a
geometry-conditioned classification token inside a private Transformer to
predict the attribute probability. Freezing the shared image backbone ensures
that missing or noisy supervision in one clinical attribute never perturbs
segmentation boundaries or any other classification expert
(Appendix~\ref{app:image-views}).
\end{itemize}
\subsection{Multi-attribute partial correspondence and bidirectional recovery}
\label{sec:report-matching}
\begin{figure*}[t]
\centering
\includegraphics[width=\textwidth]{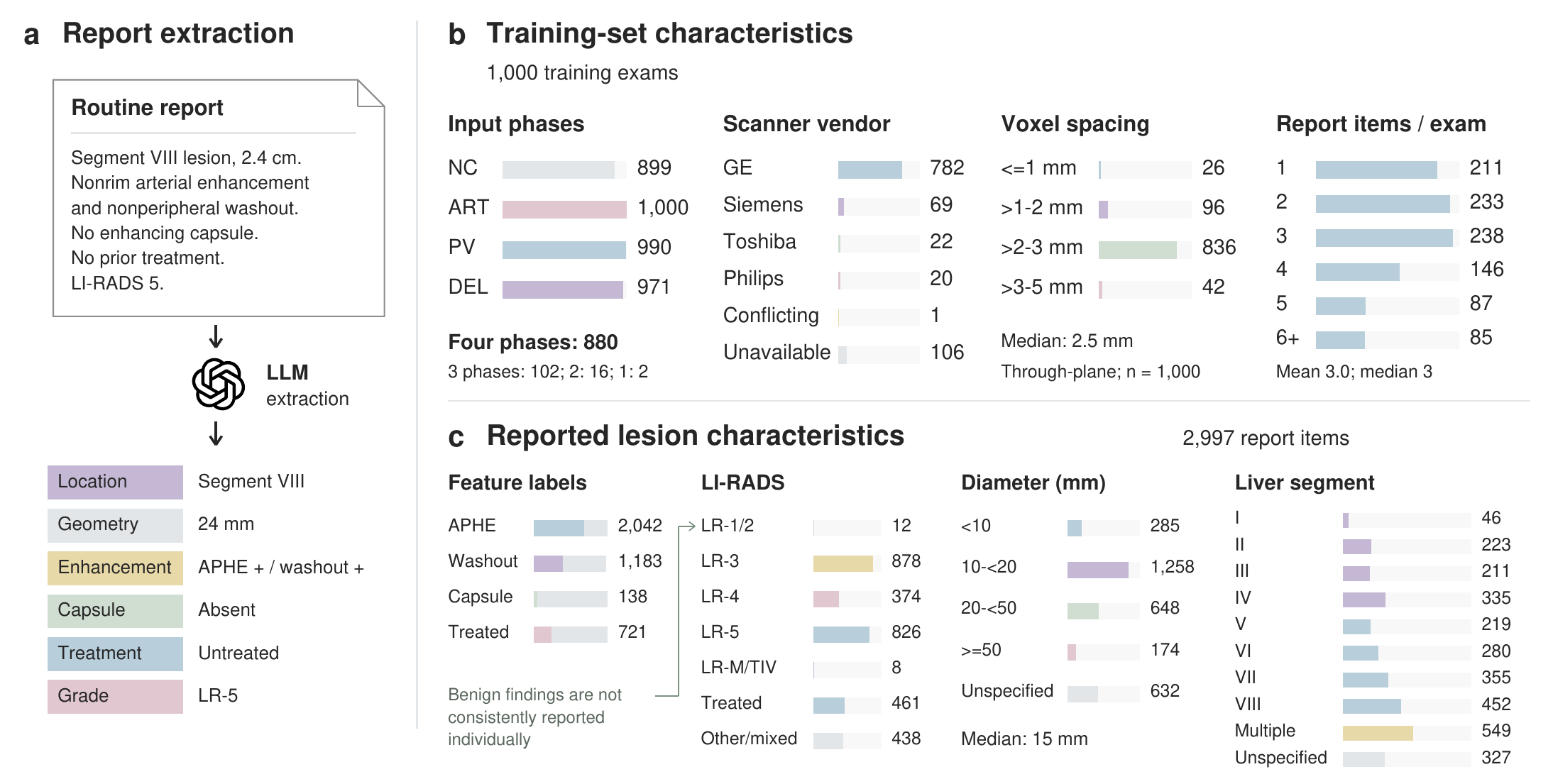}
\caption{Routine-report extraction and 1,000-examination adaptation cohort characteristics.
(a) Schematic LLM extraction of structured observation fields from narrative CT
report text.
(b) Acquisition phases, scanner vendors (available for 894 examinations),
arterial reference voxel spacing, and extracted report items per examination
(mean 3.0, median 3, range 1--14) across the randomly sampled 1,000-examination
LI-RADS training cohort.
(c) Attribute distributions across 2,997 extracted report items: enhancement
and treatment features (colored: positive, with positive counts labeled; gray:
negative; white: unknown), LI-RADS categories (with LR-TR grouped as
\textit{Treated} and benign LR-1/2 frequently grouped or omitted in routine
reporting \citep{acr2018liradsreporting}), explicit diameters (2,365 items;
median 15~mm), and Couinaud locations (\textit{Multiple}: multi-segment items).}
\label{fig:report-extraction}
\end{figure*}

Routine clinical reports are partial, noisy observation sets: radiologists
selectively omit or group secondary small foci when dominant tumors take
priority, leave absent or subtle enhancement features unstated or hedged, and describe
coexisting nodules or discontinuous through-plane vessel segments within the
same Couinaud segment under variable diameter measurements. To avoid both
coarse segment-level pooling \citep{rsuper2025,bassi2026reportsupervision,ge2026msrsuper}
and brittle one-to-one matching, LiSTAR resolves correspondence in four steps:

\textbf{Noise-preserving report extraction:}
A schema-constrained large language model (LLM) parses each routine report offline into
structured report items $R_i=\{r_{ij}\}_{j=1}^{m_i}$ over $(s,g,e,t)$,
recording an explicit boolean support flag $m_{jf}^{\mathrm{rep}}\in\{0,1\}$
for each attribute $f\in\mathcal F$ (location, size, APHE, washout, capsule,
and treatment; Figure~\ref{fig:report-extraction}). Omitted, hedged, or
conflicting report fields are assigned $m_{jf}^{\mathrm{rep}}=0$ (unknown), and
non-individual summaries (such as ``scattered subcentimeter hypodensities'')
are flagged as grouped items and excluded from point supervision
(Appendix~\ref{app:method-implementation}).

\textbf{Support-masked multi-attribute compatibility:}
In parallel, the frozen synthetic lesion detector and assessment network extract
unique candidate crops $\{c_{ik}\}_{k=1}^{K_i}$ with predicted attributes and
image-support indicators $m_{kf}^{\mathrm{img}}\in\{0,1\}$. Compatibility
$S_{jk}$ between report item $j$ and candidate $k$ aggregates signed attribute
agreement $\phi_f(r_{ij},c_{ik})\in[-1,1]$ strictly over jointly supported
fields ($m_{jkf}=m_{jf}^{\mathrm{rep}}m_{kf}^{\mathrm{img}}\in\{0,1\}$):
\begin{equation}
S_{jk}=\sum_{f\in\mathcal F}\alpha_f\,m_{jkf}\,\omega_{jkf}\,\phi_f(r_{ij},c_{ik}),
\label{eq:compatibility-score}
\end{equation}
\noindent weighted by joint evidence reliability $\omega_{jkf}\in[0,1]$ and
prespecified family weights $\alpha_f$. Location compares Couinaud segment
probabilities against the reported segment set, size measures agreement with a
tolerant report diameter interval, and binary clinical attributes compare
predicted probabilities against reported polarity. Because $m_{jkf}=0$
contributes identically zero, unstated or hedged report attributes introduce no
false mismatch penalty (exact $\phi_f$ definitions in
Appendix~\ref{app:supervision-policies}).

\textbf{Soft partial assignment with unassigned state:}
To resolve within-segment ambiguity across all report items and candidates in
examination $i$ without forcing noisy or unlocalized text onto normal anatomy,
we solve an entropy-regularized partial-assignment problem over soft
assignment weights $q_{jk}\ge 0$ and an explicit unassigned state
(\textit{None} in Figure~\ref{fig:learning-workflow}b), weight
$q_{j,\varnothing}\ge 0$ with candidate-count-adjusted null baseline
$s_{j,\varnothing}$:
\begin{equation}
\begin{split}
&\max_{q_{jk}\ge 0,\,q_{j,\varnothing}\ge 0}\;
\sum_{j=1}^{m_i}\!\left(\sum_{k=1}^{K_i} q_{jk}S_{jk}
+q_{j,\varnothing}s_{j,\varnothing}
+\tau\,\mathcal H(q_{j,\cdot},q_{j,\varnothing})\right)\\
&\text{s.t.}\quad
\sum_{k=1}^{K_i} q_{jk}+q_{j,\varnothing}=1\;\;(\forall j),
\qquad
\sum_{j=1}^{m_i} q_{jk}\le 1\;\;(\forall k),
\end{split}
\label{eq:partial-correspondence}
\end{equation}
\noindent where $\mathcal H$ is Shannon entropy at temperature $\tau$. Row
normalization distributes fractional weight across plausible candidates when
multiple nodules share a segment while routing discordant or unseen report
descriptions to $q_{j,\varnothing}$, whereas the per-candidate capacity
constraint $\sum_{j=1}^{m_i}q_{jk}\le 1$ prevents distinct documented
observations from collapsing onto a single candidate
(solver settings in Appendix~\ref{app:supervision-policies}).

\textbf{Bidirectional verification and missed-lesion recovery:}
Image--report correspondence operates bidirectionally to guard against both
noisy text and cold-start detector misses. In the image-to-report direction,
promoting a matched candidate to a positive spatial detector target requires
valid intrahepatic image support, absence of deep portal-venous vessel
conflict, and assessment-network credibility, filtering out loose text matches
on vessels or parenchymal artifacts. In the reverse report-to-image
direction, whenever a documented finding lacks strong initial detector
proposals, the frozen assessment network evaluates candidate locations within
the reported Couinaud segment; locations passing observation-credibility and
report-compatibility gates enter the positive target pool, while unlinked
report territories and grouped findings remain protected from negative
supervision (Appendix~\ref{app:supervision-policies}).

\subsection{Report-guided adaptation to real examinations}
\label{sec:task-transfer}\label{sec:spatial-supervision}
Using fixed supervision targets constructed from these matches across the
1,000-examination training cohort, LiSTAR adapts the clinical-feature experts
and the lesion detector separately alongside synthetic replay, while keeping
the shared image backbone and synthetic segmentation expert frozen to preserve
sharp 3D lesion boundaries.

\subsubsection{Decoupled clinical-feature learning}
For each candidate $k$ and clinical attribute $h$, known report labels
$y_{jh}\in\{0,1\}$ transfer as a match-weighted soft average over supported
items, whereas unknown report attributes ($m_{jh}^{\mathrm{rep}}=0$) and
unassigned mass $q_{j,\varnothing}$ contribute zero loss. If a candidate
receives plausible weight from two report items with opposing labels
($y_{jh}=1$ and $y_{j'h}=0$), LiSTAR abstains on attribute $h$ for that
candidate. The
four report-documented clinical-feature experts (treatment, APHE, washout, and capsule)
are updated independently using confidence-weighted binary cross-entropy over
balanced real and synthetic crops (Section~\ref{sec:implementation}; exact
soft-target formula in Appendix~\ref{app:method-implementation}). On the separate 348-examination
(165-patient) validation cohort, we compare the synthetic and adapted versions
of each clinical-feature expert on matched segment-and-size candidate pairs and
select the version minimizing class-balanced binary cross-entropy, preserving
balanced synthetic priors whenever routine report labels for an attribute are
sparse or skewed toward positive mentions. The deployed vascular filter uses
the synthetic observation expert and the adapted vessel expert.

\begin{figure}[pos=!htbp]
\centering
\includegraphics[width=\columnwidth]{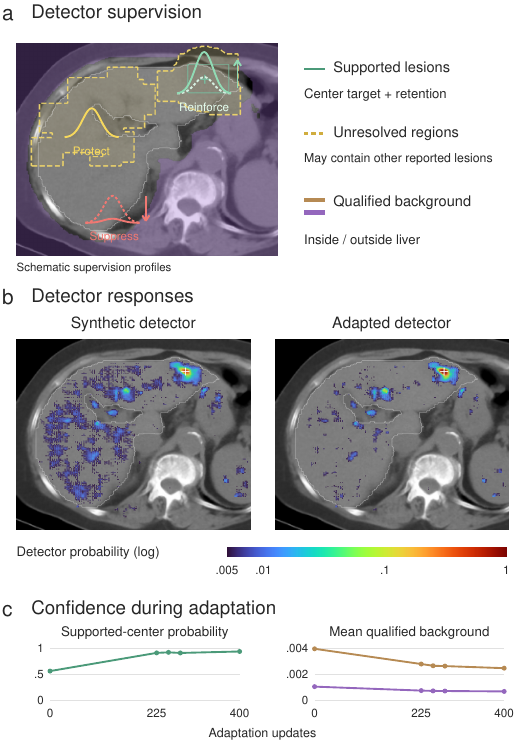}
\caption{Three-regime selective spatial supervision during detector adaptation.
(a) Supervision partition on an example training CT slice matching Figure~\ref{fig:learning-workflow}b: green marks \textit{supported lesions} ($\Omega_i^{+}$: center target and retention region, \textit{Reinforce}), pale yellow with dashed gold borders marks \textit{unresolved regions} ($\Omega_i^{\mathrm{prot}}$: unmatched proposals or report territories that may contain other lesions, \textit{Protect}), and purple marks extrahepatic \textit{qualified background} ($\Omega_i^{-}$: inside and outside liver, \textit{Suppress}), alongside schematic Gaussian supervision profiles.
(b) Confidence heatmaps of the \textit{synthetic detector} and \textit{adapted detector} after 400 updates on a shared logarithmic color scale.
(c) Supported-center probability and mean intrahepatic (ochre) and extrahepatic (purple) qualified-background probabilities across snapshots at 0, 225, 250, 275, and 400 updates.}
\label{fig:detector-learning}
\end{figure}

\subsubsection{Three-regime selective detector learning}
To learn from selectively reported scans without suppressing unmentioned small
lesions, each real examination is partitioned into the three disjoint spatial
supervision regimes shown in Figures~\ref{fig:learning-workflow}b
and~\ref{fig:detector-learning}a:
\begin{enumerate}
\item \textbf{Supported lesions ($\Omega_i^{+}$, \textit{Reinforce}):}
accepted candidate centers $c_k$ with match weights $q_k$, high-confidence
proposal retention boxes $\Omega_i^{\mathrm{ret}}$, and supported report
diameter intervals $[a_k,b_k]$, which receive positive center, retention, and
extent targets;
\item \textbf{Unresolved regions ($\Omega_i^{\mathrm{prot}}$, \textit{Protect}):}
unmatched initial candidate boxes, grouped report items, and unresolved report
segment territories that may contain other lesions, which incur zero negative
loss; and
\item \textbf{Qualified background ($\Omega_i^{-}=\Omega_{i,\mathrm{in}}^{-}\cup\Omega_{i,\mathrm{out}}^{-}$, \textit{Suppress}):}
anatomically verified intrahepatic vessel negatives, low-confidence
intrahepatic parenchyma separated from all initial proposal boxes, and
extrahepatic regions in scans without tumor in vein, strictly excluding
$\Omega_i^{+}\cup\Omega_i^{\mathrm{prot}}$, which receive negative background
targets.
\end{enumerate}

Let $\ell_v$ ($p_v=\sigma(\ell_v)$) denote the adapted-detector logit during
training and $\ell_v^0$ ($p_v^0=\sigma(\ell_v^0)$) the detached
synthetic-detector logit. On $\Omega_i^{+}$, confidence-weighted center
supervision $\mathcal L_{\mathrm{center}}$ is paired with a one-sided downward
logit-retention penalty $\mathcal L_{\mathrm{retain}}$ on $[\ell_v^0-\ell_v]_+$
within $\Omega_i^{\mathrm{ret}}$ (preventing adaptation from erasing lesions
already caught by synthesis) and a log-interval extent loss
$\mathcal L_{\mathrm{extent}}$ penalizing predicted axial box diameters outside
$[a_k,b_k]$. On $\Omega_i^{-}$, the background objective
$\mathcal L_{\mathrm{bg}}$ combines zero-target cross-entropy with one-sided
upward logit-drift ($\mathcal L_{\mathrm{drift}}$ on $[\ell_v-\ell_v^0]_+$) and
tail penalties that curb emerging false-positive spikes across cirrhotic
parenchyma (exact voxel formulas in Appendix~\ref{app:method-implementation}).
Optimizing alongside synthetic replay yields the real-data detector objective:
\begin{equation}
\begin{split}
\mathcal L_{\mathrm{det}}^{\mathrm{real}}={}&\mathcal L_{\mathrm{center}}(\Omega_i^{+})
 +\lambda_{\mathrm{retain}}\mathcal L_{\mathrm{retain}}(\Omega_i^{\mathrm{ret}})\\
 &+\lambda_{\mathrm{extent}}\mathcal L_{\mathrm{extent}}(\Omega_i^{+})
 +\mathcal L_{\mathrm{bg}}(\Omega_i^{-}).
\end{split}
\label{eq:detector-adaptation}
\end{equation}

\subsection{Image-only inference and structured reporting}
\label{sec:image-only-inference}
At inference, LiSTAR operates autonomously on multiphase CT images without
report inputs or user prompts (Figure~\ref{fig:learning-workflow}c). The
examination-level lesion detector proposes 3D candidates across the scan,
forwarding detections at or above a detector threshold to the lesion-level assessment
network. To preserve subtle arterial or indeterminate nodules while removing
vascular false positives, the vascular filter rejects a candidate only when the assessment
network scores it simultaneously as unlikely observation and high-confidence
vessel.

Retained voxel mask probabilities are mapped back to the native CT grid via
inverse physical transforms, where the connected component containing the
candidate center above the mask threshold defines the 3D instance mask.
Each instance receives an observation identifier that links its 3D mask to
its predicted Couinaud segment, maximum physical axial diameter, detector
confidence, and assessment probabilities for observation presence, vessel,
treatment, APHE, washout, and enhancing capsule. These fields form a structured
observation record shared by the image overlays, measurements, and report.

Anatomical segment and vessel masks provide location and vascular context.
Template-based rendering converts each observation's location, diameter,
feature calls, and treatment status into findings text and a LI-RADS-based
assessment. Shared observation identifiers link the Findings and Impression
sections to the native-space masks. Anatomical localization, vascular context,
feature-to-text rules, and examination-level assembly are detailed in
Appendix~\ref{app:structured-report}; Figure~\ref{fig:test-lesion-comparison}
illustrates the resulting report cards.

\section{Experimental design}
\label{sec:experiments}
We evaluate LiSTAR across a temporally held-out post-2023 internal test cohort
at UCSF, an independent external hospital test cohort at Zuckerberg San
Francisco General Hospital (ZSFG), and four public external CT cohorts, testing
whole-examination lesion detection, segmentation, sizing, and synthetic-to-real
report adaptation without manual real-lesion training annotations.

\subsection{Cohorts and reference standards}
\label{sec:exp-data}
This retrospective study was approved by the UCSF Institutional Review Board
with a waiver of informed consent, and was conducted in accordance with the
Declaration of Helsinki.

LiSTAR training, report adaptation, clinical-feature expert selection, and
local control training used UCSF examinations acquired from 2013 through 2023.
The internal test examinations were acquired in 2024 and 2025. For both hospitals,
we randomly sampled multiphase CT examinations identified by a LI-RADS
report search without enrichment by lesion size or subtype. Reports were
available for every test examination. Extraction identified an explicit
LI-RADS category in 94\% of UCSF and 92\% of ZSFG test reports
(Figure~\ref{fig:cohort-atlas}).

\subsubsection{Development cohorts (UCSF, 2013--2023)}
All development and validation examinations were acquired at UCSF between 2013
and 2023 (patient-level partitioning in Appendix~\ref{app:evaluation}).

\textbf{Synthetic cohort:}
Cold-start pretraining uses 2,601 synthetic multiphase CT examinations
generated from 191 UCSF host patients, with 27 examinations from six separate
patients held out for synthetic validation.

\textbf{Report-supervision cohort:}
The report-supervision cohort comprises 1,000 report-paired UCSF examinations from 575
patients (2013--2023; imaging and extracted-finding distributions in
Figure~\ref{fig:report-extraction}). Matched report--candidate pairs from this cohort
provide supervision for detector adaptation.
Clinical-feature expert selection uses a
separate UCSF validation cohort of 348 examinations from 165 patients.

\textbf{Supervised-control cohort:}
The five locally trained controls use 166 manually contoured lesion regions
from 50 UCSF training examinations acquired during 2013--2023, with MedNeXt-B controls selecting
checkpoints on five validation examinations and fine-tuned MULLET selecting on
four separate validation examinations. All control patients are excluded from
LiSTAR's report-supervision and evaluation cohorts, and manual lesion contours
are used strictly by the control models.

\subsubsection{Test cohorts}
\begin{figure*}[p]
\centering
\includegraphics[width=\textwidth]{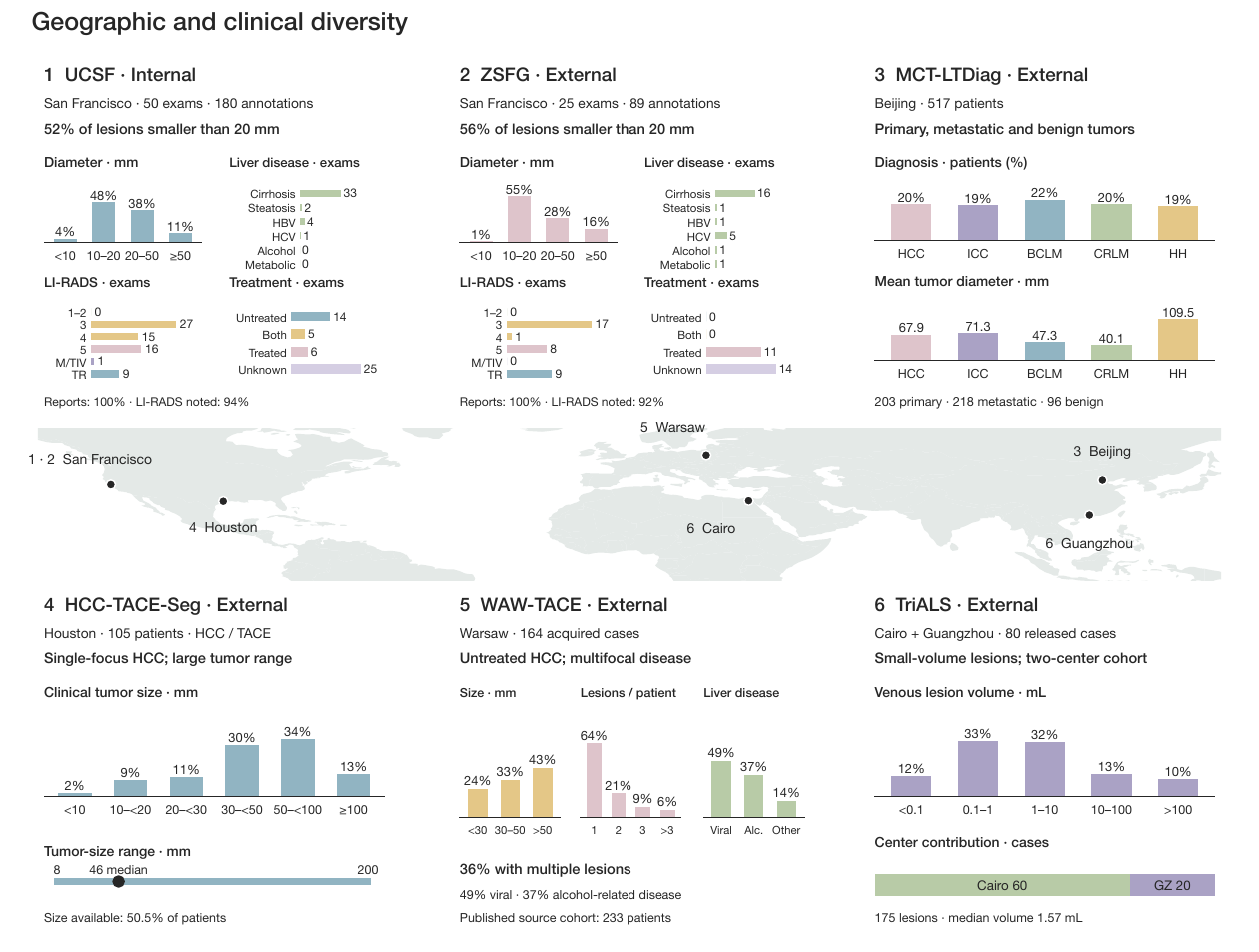}
\caption{Geographic and clinical composition of the internal (UCSF) and five external test cohorts.
Numbered callouts link each cohort profile to its collection city on a
borderless Natural Earth land silhouette. Lesion-size histograms cover
all 180 post-2023 UCSF and 89 external ZSFG radiologist-reviewed contours
(mask-derived axial Feret diameters), alongside nonexclusive examination-level
liver-disease, LI-RADS, and treatment-status summaries extracted from clinical
reports for all UCSF and ZSFG examinations (M/TIV: LR-M and tumor in vein;
TR: post-treatment categories; metabolic disease: documented NAFLD, NASH,
MASLD, or MASH). Public-cohort panels summarize published diagnostic subtypes
and mean 3D tumor diameters in MCT-LTDiag~\citep{wu2026mct} (ICC,
intrahepatic cholangiocarcinoma; BCLM and CRLM, breast- and colorectal-cancer
liver metastases; HH, hemangioma), clinical sizes in HCC-TACE-Seg (available
for 50.5\% of patients)~\citep{moawad2023hcctace}, source-cohort characteristics
in WAW-TACE (233 published patients; 164 acquired)~\citep{waw2024}, and venous
lesion volumes (175 lesions) and center distribution across the 80-case TriALS
release~\citep{elbatel2026trials}.}
\label{fig:cohort-atlas}
\end{figure*}

Figure~\ref{fig:cohort-atlas} summarizes the geographic and clinical
composition of the post-2023 UCSF internal test cohort and the five external
test cohorts (ZSFG plus four public datasets).

\textbf{Internal temporal test cohort (UCSF, post-2023):}
To evaluate temporal generalization after the 2013--2023
development cutoff within the training institution, board-certified abdominal
radiologists delineated or reviewed 3D reference contours for 180 lesions across
50 UCSF examinations acquired in 2024--2025. Primary evaluation in
Table~\ref{tab:final-spatial} and the detector-transfer curves score all 173
lesions measuring at least 10~mm in axial mask diameter.

\textbf{External hospital test cohort (ZSFG):}
To evaluate cross-institution external generalization with complete lesion-level
3D references, board-certified abdominal radiologists delineated or reviewed 89
lesions across 25 multiphase CT examinations from Zuckerberg San Francisco
General Hospital (ZSFG; acquired 2018--2026), an independent safety-net hospital
with separate scanners and patient population completely excluded from
pretraining, report adaptation, and validation. Primary evaluation scores all 88
lesions measuring at least 10~mm in axial mask diameter. Across both UCSF and
external ZSFG, readers were instructed to contour every visible focal liver
lesion across the examination rather than only the two to three dominant
observations typically itemized in routine clinical reports, ensuring that
sensitivity and false-positive rates reflect complete whole-liver inventories.
Each reader-assigned lesion instance defines one reference, including multi-part
contours (Appendix~\ref{app:evaluation}), and all 13 evaluated configurations
are scored against identical references.

\textbf{Public external test cohorts:}
We further evaluate frozen-model external transfer across four public liver CT cohorts:
MCT-LTDiag (517 multiphase examinations spanning five tumor diagnoses,
excluding lesions below 1~cm)~\citep{wu2026mct}, HCC-TACE-Seg (105
examinations with one manually contoured pre-TACE HCC target per
patient)~\citep{moawad2023hcctace}, WAW-TACE (164 baseline multiphase HCC examinations from the 233-patient cohort)~\citep{waw2024}, and TriALS (80
two-center contrast-limited and multiphase examinations with noncontrast primary
and portal-venous secondary annotations)~\citep{elbatel2026trials}. Because
these public cohorts annotate designated target tumors rather than exhaustive
inventories of coexisting small or indeterminate foci, evaluation measures
examination-level sensitivity, whole-union Dice, and annotated-voxel coverage
against each scan's supplied native reference union (excluding separately
labeled necrosis in HCC-TACE-Seg), without treating unannotated liver detections
as false positives. After excluding scans lacking an arterial phase or valid
native reference masks (Appendix~\ref{app:evaluation}), evaluation covers 517
MCT-LTDiag, 70 HCC-TACE-Seg, 150 WAW-TACE, and 75 TriALS primary noncontrast
examinations. The secondary TriALS analysis uses 74 portal-venous examinations.
We inspected WAW-TACE only during early prototyping and excluded it from training
and validation. All four public evaluations used the same frozen LiSTAR checkpoint and thresholds.

\subsection{Comparators and supervision budgets}
\label{sec:exp-baselines}
On both the post-2023 UCSF internal cohort and the external ZSFG hospital
cohort, we compare LiSTAR against seven released checkpoints spanning
synthetic, generalist, and multiphase liver segmentation
(SyntheticTumors, Universal Model, DiffTumor, PanCancerSeg, SmoothSegNet,
MULLET, and TotalSegmentator \texttt{liver\_lesions}~\citep{hu2023synthetictumors,liu2023universal,chen2024difftumor,pancancerseg2026,wang2025smoothsegnet,wu2023mullet,nicoli2025liverlesions})
and five locally trained controls. Fine-tuned MULLET and supervised MedNeXt-B
train on the 50 manually contoured 2013--2023 UCSF examinations; Mean Teacher
adds the 1,000-examination unlabeled UCSF adaptation
pool~\citep{tarvainen2017meanteacher}; and report--image CLIP and R-Super use
the same 50 contoured scans plus the 1,000 report-paired UCSF examinations.
Appendix Table~\ref{tab:training-supervision} records the matched multiphase
inputs, selection budgets, and inference postprocessing for these local
controls. Public external evaluations compare LiSTAR against the four locally
trained MedNeXt-B controls, omitting external checkpoints whose training sets
have unverified independence from these public cohorts. Every method processes
complete image volumes at inference using its documented preprocessing, and all
predictions are mapped back to a common native CT grid for scoring.

\subsection{Implementation details}
\label{sec:implementation}
\paragraph{Real-data adaptation.}
The lesion detector adapts for $T_{\mathrm{det}}=400$ optimizer updates, while
the assessment network retains its synthetic-trained segmentation expert and
adapts the four report-documented clinical-feature experts independently for $T_h=100$ updates each. Both
stages use AdamW (learning rate $2\times10^{-5}$, weight decay 0.01,
gradient-norm clip 1.0). Each effective detector batch contains eight
examinations (four real, two original synthetic, and two targeted synthetic
renders matched to training-report attribute distributions;
Appendix~\ref{app:method-implementation}), and each expert batch contains four crops (one real positive, one real
negative, one synthetic positive, and one synthetic negative), where one update
denotes one optimizer step after gradient accumulation. Detector loss weights
are $\lambda_{\mathrm{retain}}=5$, $\lambda_{\mathrm{extent}}=0.1$,
$\lambda_{\mathrm{in}}=0.3$, $\lambda_{\mathrm{out}}=1$,
$\lambda_{\mathrm{drift}}=0.3$, and $\lambda_{\mathrm{tail}}=0.3$, with
background cutoff $\tau_{\mathrm{bg}}=0.01$, margin $m_{\mathrm{bg}}=10$~mm,
tail fraction $\rho=0.01$, and fallback cap $q_{\max}=0.5$.

\paragraph{Validation selection and operating points.}
On the 348-examination (165-patient) validation cohort, synthetic and adapted
clinical-feature experts are compared on identical candidate crops paired unambiguously
one-to-one with report findings by Couinaud segment and predicted size (with
current LR-3/4/5 denoting untreated lesions and LR-TR denoting treated sites).
For each attribute with both positive and negative validation labels, we select
the expert minimizing class-balanced binary cross-entropy with patient-level
bootstrap intervals; observation, vessel, and segmentation retain fixed
configurations where independent candidate validation labels are unavailable.
Feature-call thresholds for single-examination category evaluation are set on
the 346 validation examinations disjoint from UCSF test patients
(Section~\ref{sec:exp-exam}).

LiSTAR uses a mask threshold of $\tau_{\mathrm{mask}}=0.5$. For Table~\ref{tab:final-spatial},
we selected a common operating point based on sensitivity and false positives
per examination on the UCSF and ZSFG cohorts. We retain candidates with
$p_{\mathrm{det}}\geq0.105$ unless both $p_{\mathrm{obs}}<0.15$ and
$p_{\mathrm{vessel}}>0.99$. Each retained mask must intersect the predicted
liver expanded by 10~mm (Appendix~\ref{app:liver-margin}).
The four public cohorts use a separate frozen protocol. It retains candidates with
$p_{\mathrm{det}}\geq0.10$ unless both $p_{\mathrm{obs}}<0.05$ and
$p_{\mathrm{vessel}}>0.95$.

Controlled detector-transfer curves isolate
detector adaptation by pairing the synthetic and report-adapted detectors with
the synthetic segmentation expert across five $p_{\mathrm{det}}$ thresholds.

\subsection{Evaluation metrics and subgroup analyses}
\label{sec:exp-metrics}
\paragraph{Lesion-level spatial endpoints (post-2023 UCSF and external ZSFG).}
Lesion sensitivity and false positives per examination (FP/exam) are scored via
one-to-one assignment between predicted 26-connected components and eligible
reference lesions ($\geq10$~mm) at strictly greater than 1\% reference-volume
overlap (Appendix~\ref{app:spatial-scoring}). Unmatched predictions count as
false positives when their axial diameter exceeds 10~mm and they cover
at most 1\% of each annotated subcentimeter lesion. All-reference Dice averages volumetric overlap
across all eligible references, assigning zero to missed lesions so that the
metric reflects both detection and boundary delineation. Diameter
mean absolute error (MAE) measures physical size accuracy across detected
lesions by comparing maximum in-plane axial Feret diameters between each
reference mask and the union of intersecting predicted components. Size strata partition annotated lesions into 10--$<20$, 20--$<50$, and
$\geq50$~mm. In addition, we stratify UCSF and external ZSFG detections across the 53
category-linked reference lesions with verified per-instance LI-RADS or treatment
labels (30 LR-3, nine LR-4, ten LR-5, and four treated sites, keeping the
remaining 208 unlinked lesions separate without propagating examination-level
categories) and compare complete four-phase
acquisitions (71 examinations) against three-phase acquisitions lacking
noncontrast CT (four post-2023 UCSF examinations, 11 eligible lesions).

For Table~\ref{tab:final-spatial}, 95\% confidence intervals are the 2.5th and
97.5th percentiles of 2,000 patient-cluster bootstrap resamples, drawn
separately within each site. Each draw retains all examinations and lesions
of the sampled patients, uses the same sampled patients across methods, and
recomputes each metric from its pooled numerator and denominator.

\paragraph{Public external native-union endpoints.}
Across MCT-LTDiag, HCC-TACE-Seg, WAW-TACE, and TriALS, arterial-phase
predictions are mapped to each dataset's native reference CT grid (portal-venous
for MCT-LTDiag, native target series for HCC-TACE-Seg and WAW-TACE, and
noncontrast primary or portal-venous secondary grids for TriALS) via
image-derived inverse transforms and nearest-neighbor interpolation, keeping
the complete native reference union in the denominator. Examination-level
sensitivity measures the percentage of examinations whose prediction overlaps
strictly more than 1\% of the supplied tumor union, complemented by
examination-averaged whole-union Dice and annotated-voxel coverage. Subgroup
analyses stratify MCT-LTDiag by its five published tumor diagnoses;
HCC-TACE-Seg, WAW-TACE, and TriALS by the maximum axial Feret diameter of the
largest 26-connected reference component ($<20$, 20--$<50$, and $\geq50$~mm;
foreground volume computed in milliliters from native voxel geometry);
HCC-TACE-Seg by recorded overlapping liver conditions (cirrhosis, viral
hepatitis, hepatitis B, hepatitis C, and alcohol history); WAW-TACE by
liver-disease etiology (viral, alcohol-related, and other); and TriALS by
acquisition hospital (Ain Shams University and Sun Yat-sen University).

\subsection{Structured reporting and controlled comparisons}
\label{sec:exp-exam}
On the 50-examination post-2023 UCSF test cohort, lesion-level enhancement
assessment evaluates radiologist-reviewed APHE, washout, and enhancing-capsule
labels across untreated lesions. Explicitly uncertain or non-assessable fields
and unreviewed capsule labels are excluded from the corresponding feature
analysis, whereas unreviewed treatment, APHE, and washout fields are coded
absent per protocol. Each reference mask is paired with the accepted candidate
crop having the largest native-mask overlap ($>1\%$ reference volume); of 115
eligible untreated lesions, 110 are detected across 49 examinations.
Validation-selected LiSTAR and synthetic-only clinical-feature experts are
scored on identical crops using uncalibrated probabilities, with 95\% AUROC
confidence intervals from 2,000 patient-level bootstrap resamples.

For single-examination category evaluation, continuous feature probabilities
are binarized at per-feature thresholds maximizing Youden's $J$ on the 346
validation examinations disjoint from UCSF test patients (0.713, 0.257, and
0.414 for APHE, washout, and capsule in LiSTAR; 0.713, 0.261, and 0.513 for
synthetic-only pretraining). A separate report-to-mask review of the UCSF
test cohort identified 71 eligible untreated LR-3, LR-4, and LR-5 lesions (70
scored; excluding LR-M and treated sites). Single-examination categories are
assembled from each prediction's maximum native axial diameter and thresholded
APHE, washout, and capsule calls using the LI-RADS v2018 major-feature
table~\citep{acr2018core} (without prior-scan threshold growth or ancillary
features), reporting exact agreement, linear-weighted Cohen's $\kappa$, and
binary LR-3/4-versus-LR-5 agreement with 2,000 patient-level bootstrap
resamples. In an exploratory post-treatment analysis across 7 linked LR-TR
findings (5 detected), treated sites are classified as viable at APHE
probability $\geq0.5$ and nonviable at $<0.5$.

The report assembly described in Section~\ref{sec:image-only-inference}
provides the lesion-level records displayed in
Figure~\ref{fig:test-lesion-comparison}. For these qualitative cards,
binary feature calls use a 0.5 cutoff,
routing untreated predictions to single-examination LI-RADS v2018 major-feature
categorization without prior-scan threshold growth~\citep{acr2018core} and
treatment-positive predictions to a post-treatment summary (with
peripheral-to-core attenuation measurements for rim-dominant enhancement in
Appendix~\ref{app:rim-enhancement} and author-reviewed clinical-reference
summaries coding undocumented prior therapy as untreated).

Spatial metrics are reported with patient-level bootstrap confidence intervals
(Table~\ref{tab:final-spatial}), with diameter MAE interpreted alongside lesion
sensitivity because each method is
sized over its own detected subset. Across the post-2023 UCSF temporal cohort
(50 examinations, 173 eligible lesions) and the external ZSFG hospital cohort
(25 examinations, 88 eligible lesions), we compare synthetic and report-adapted detectors at
five confidence thresholds with synthetic segmentation fixed. For the full
pipelines, we linearly interpolate sensitivity at 1.5 and 2.5 FP/exam,
applying the same weights to size strata. We also compare two assessment
checkpoints on UCSF with identical proposals, masks, and liver filtering.
The checkpoints share the adapted vessel expert and differ in the observation
expert used for vascular filtering.
\section{Results}
\label{sec:results}

\subsection{Internal temporal and external hospital detection and segmentation}
Evaluated across 261 eligible lesions ($\geq 10$~mm) on the post-2023 UCSF
internal temporal cohort (50 examinations from 2024--2025, 173 lesions) and the
independent external ZSFG hospital cohort (25 examinations, 88 lesions), LiSTAR
achieved the highest lesion sensitivity and all-reference Dice among all 13
evaluated configurations on both cohorts (Table~\ref{tab:final-spatial}). LiSTAR reached 91.33\%
sensitivity and 46.51\% Dice on post-2023 UCSF and 84.09\% sensitivity and
46.63\% Dice on external ZSFG, at 2.34 and 3.12 false positives per
examination, yielding 88.89\% pooled sensitivity at 2.60 false positives per
examination.

\begin{table*}[tb]
\centering\small
\setlength{\tabcolsep}{3pt}
\caption{Detection and segmentation of lesions $\geq10$ mm on the post-2023 internal temporal cohort at UCSF (50 examinations, 173 lesions; acquired 2024--2025 after the 2013--2023 training cutoff) and the external hospital cohort at ZSFG (25 examinations, 88 lesions). Values are point estimates with 95\% patient-cluster bootstrap confidence intervals beneath (2,000 resamples). Sensitivity and Dice are percentages; FP/exam is false positives per examination (unmatched predictions measuring 1 cm or less are excluded from FP counts). All-reference Dice assigns zero to missed lesions; diameter MAE (mm) is computed over each method's detected lesions. MULLET (fine-tuned) uses 50 annotated UCSF training examinations and checkpoint selection on four separate validation examinations. Bold indicates the best sensitivity, FP/exam, and Dice at each site (scoring details in Section~\ref{sec:exp-metrics}).}
\label{tab:final-spatial}
\footnotesize
\begin{tabular*}{\textwidth}{@{\extracolsep{\fill}}lrrrrrrrr@{}}
\toprule
& \multicolumn{4}{c}{UCSF: internal} & \multicolumn{4}{c}{ZSFG: external}\\
\cmidrule(lr){2-5}\cmidrule(lr){6-9}
Method & Sens.$\uparrow$ & FP/exam$\downarrow$ & Dice$\uparrow$ & MAE$\downarrow$ & Sens.$\uparrow$ & FP/exam$\downarrow$ & Dice$\uparrow$ & MAE$\downarrow$\\
\midrule
\multicolumn{9}{l}{\textit{Released weights}}\\
SyntheticTumors & \shortstack[c]{20.81\\[-1pt]{\scriptsize(9.9--33.5)}} & \shortstack[c]{2.22\\[-1pt]{\scriptsize(1.16--3.53)}} & \shortstack[c]{6.35\\[-1pt]{\scriptsize(1.7--12.6)}} & \shortstack[c]{9.89\\[-1pt]{\scriptsize(6.77--16.57)}} & \shortstack[c]{17.05\\[-1pt]{\scriptsize(9.2--26.2)}} & \shortstack[c]{2.08\\[-1pt]{\scriptsize(0.96--3.44)}} & \shortstack[c]{6.94\\[-1pt]{\scriptsize(2.9--11.6)}} & \shortstack[c]{14.35\\[-1pt]{\scriptsize(8.05--25.93)}}\\
Universal Model & \shortstack[c]{26.01\\[-1pt]{\scriptsize(16.5--35.9)}} & \shortstack[c]{3.24\\[-1pt]{\scriptsize(2.14--4.63)}} & \shortstack[c]{9.46\\[-1pt]{\scriptsize(4.5--15.4)}} & \shortstack[c]{11.04\\[-1pt]{\scriptsize(7.83--16.38)}} & \shortstack[c]{23.86\\[-1pt]{\scriptsize(14.9--33.7)}} & \shortstack[c]{2.92\\[-1pt]{\scriptsize(1.52--4.84)}} & \shortstack[c]{11.18\\[-1pt]{\scriptsize(6.2--17.2)}} & \shortstack[c]{15.68\\[-1pt]{\scriptsize(6.01--33.80)}}\\
DiffTumor & \shortstack[c]{35.26\\[-1pt]{\scriptsize(24.9--45.9)}} & \shortstack[c]{3.64\\[-1pt]{\scriptsize(2.14--5.36)}} & \shortstack[c]{12.23\\[-1pt]{\scriptsize(6.5--18.9)}} & \shortstack[c]{13.63\\[-1pt]{\scriptsize(9.09--20.80)}} & \shortstack[c]{28.41\\[-1pt]{\scriptsize(18.2--40.2)}} & \shortstack[c]{3.44\\[-1pt]{\scriptsize(1.84--5.52)}} & \shortstack[c]{10.89\\[-1pt]{\scriptsize(6.2--16.5)}} & \shortstack[c]{13.37\\[-1pt]{\scriptsize(7.17--22.48)}}\\
PanCancerSeg & \shortstack[c]{31.21\\[-1pt]{\scriptsize(22.4--40.4)}} & \shortstack[c]{6.34\\[-1pt]{\scriptsize(4.88--8.10)}} & \shortstack[c]{15.04\\[-1pt]{\scriptsize(10.1--20.3)}} & \shortstack[c]{11.62\\[-1pt]{\scriptsize(7.53--15.27)}} & \shortstack[c]{32.95\\[-1pt]{\scriptsize(23.1--44.3)}} & \shortstack[c]{6.84\\[-1pt]{\scriptsize(5.00--8.92)}} & \shortstack[c]{14.68\\[-1pt]{\scriptsize(8.3--22.0)}} & \shortstack[c]{24.80\\[-1pt]{\scriptsize(10.58--47.34)}}\\
SmoothSegNet & \shortstack[c]{17.34\\[-1pt]{\scriptsize(12.6--22.5)}} & \shortstack[c]{15.84\\[-1pt]{\scriptsize(13.30--18.76)}} & \shortstack[c]{2.16\\[-1pt]{\scriptsize(1.2--3.4)}} & \shortstack[c]{32.55\\[-1pt]{\scriptsize(20.67--46.71)}} & \shortstack[c]{19.32\\[-1pt]{\scriptsize(12.8--26.7)}} & \shortstack[c]{8.84\\[-1pt]{\scriptsize(7.48--10.28)}} & \shortstack[c]{1.39\\[-1pt]{\scriptsize(0.4--2.9)}} & \shortstack[c]{54.16\\[-1pt]{\scriptsize(31.76--78.15)}}\\
MULLET & \shortstack[c]{44.51\\[-1pt]{\scriptsize(37.8--52.4)}} & \shortstack[c]{1.50\\[-1pt]{\scriptsize(1.04--2.00)}} & \shortstack[c]{22.21\\[-1pt]{\scriptsize(17.9--27.5)}} & \shortstack[c]{11.84\\[-1pt]{\scriptsize(7.82--16.12)}} & \shortstack[c]{43.18\\[-1pt]{\scriptsize(31.2--55.4)}} & \shortstack[c]{1.64\\[-1pt]{\scriptsize(0.96--2.44)}} & \shortstack[c]{19.61\\[-1pt]{\scriptsize(11.4--28.3)}} & \shortstack[c]{15.05\\[-1pt]{\scriptsize(6.66--30.41)}}\\
TotalSegmentator & \shortstack[c]{29.48\\[-1pt]{\scriptsize(19.8--39.3)}} & \shortstack[c]{1.46\\[-1pt]{\scriptsize(0.90--2.19)}} & \shortstack[c]{10.78\\[-1pt]{\scriptsize(6.0--16.1)}} & \shortstack[c]{12.40\\[-1pt]{\scriptsize(9.31--17.26)}} & \shortstack[c]{25.00\\[-1pt]{\scriptsize(14.1--37.8)}} & \shortstack[c]{1.84\\[-1pt]{\scriptsize(0.96--2.84)}} & \shortstack[c]{11.16\\[-1pt]{\scriptsize(5.5--17.8)}} & \shortstack[c]{17.88\\[-1pt]{\scriptsize(8.36--41.24)}}\\
\addlinespace[2pt]
\multicolumn{9}{l}{\textit{Local controls: 50 annotated UCSF training exams}}\\
MULLET (fine-tuned) & \shortstack[c]{40.46\\[-1pt]{\scriptsize(32.8--48.4)}} & \shortstack[c]{1.12\\[-1pt]{\scriptsize(0.67--1.61)}} & \shortstack[c]{19.14\\[-1pt]{\scriptsize(15.1--23.6)}} & \shortstack[c]{10.29\\[-1pt]{\scriptsize(8.55--12.32)}} & \shortstack[c]{34.09\\[-1pt]{\scriptsize(23.9--44.4)}} & \shortstack[c]{1.40\\[-1pt]{\scriptsize(0.56--2.64)}} & \shortstack[c]{16.26\\[-1pt]{\scriptsize(10.6--22.5)}} & \shortstack[c]{17.10\\[-1pt]{\scriptsize(8.11--33.67)}}\\
MedNeXt-B (supervised) & \shortstack[c]{17.34\\[-1pt]{\scriptsize(12.1--24.0)}} & \shortstack[c]{\textbf{1.04}\\[-1pt]{\scriptsize(0.76--1.35)}} & \shortstack[c]{5.72\\[-1pt]{\scriptsize(3.4--8.6)}} & \shortstack[c]{15.71\\[-1pt]{\scriptsize(11.21--20.46)}} & \shortstack[c]{15.91\\[-1pt]{\scriptsize(9.6--24.1)}} & \shortstack[c]{\textbf{0.96}\\[-1pt]{\scriptsize(0.56--1.44)}} & \shortstack[c]{5.25\\[-1pt]{\scriptsize(2.4--8.8)}} & \shortstack[c]{11.28\\[-1pt]{\scriptsize(6.66--16.64)}}\\
MedNeXt-B Mean Teacher & \shortstack[c]{31.21\\[-1pt]{\scriptsize(24.1--39.6)}} & \shortstack[c]{2.32\\[-1pt]{\scriptsize(1.78--2.82)}} & \shortstack[c]{12.48\\[-1pt]{\scriptsize(9.1--16.7)}} & \shortstack[c]{15.55\\[-1pt]{\scriptsize(11.62--20.55)}} & \shortstack[c]{31.82\\[-1pt]{\scriptsize(22.2--42.9)}} & \shortstack[c]{1.80\\[-1pt]{\scriptsize(1.20--2.48)}} & \shortstack[c]{14.65\\[-1pt]{\scriptsize(10.2--19.8)}} & \shortstack[c]{8.81\\[-1pt]{\scriptsize(6.23--12.09)}}\\
MedNeXt-B report--image CLIP & \shortstack[c]{25.43\\[-1pt]{\scriptsize(18.5--34.0)}} & \shortstack[c]{2.20\\[-1pt]{\scriptsize(1.69--2.75)}} & \shortstack[c]{10.43\\[-1pt]{\scriptsize(7.3--14.1)}} & \shortstack[c]{13.28\\[-1pt]{\scriptsize(9.44--18.18)}} & \shortstack[c]{28.41\\[-1pt]{\scriptsize(20.2--38.6)}} & \shortstack[c]{2.44\\[-1pt]{\scriptsize(1.68--3.32)}} & \shortstack[c]{10.07\\[-1pt]{\scriptsize(6.5--14.2)}} & \shortstack[c]{18.76\\[-1pt]{\scriptsize(10.47--29.38)}}\\
MedNeXt-B R-Super & \shortstack[c]{31.21\\[-1pt]{\scriptsize(23.9--39.7)}} & \shortstack[c]{3.00\\[-1pt]{\scriptsize(2.43--3.58)}} & \shortstack[c]{11.20\\[-1pt]{\scriptsize(8.3--14.8)}} & \shortstack[c]{11.80\\[-1pt]{\scriptsize(9.23--14.81)}} & \shortstack[c]{32.95\\[-1pt]{\scriptsize(22.1--45.8)}} & \shortstack[c]{3.08\\[-1pt]{\scriptsize(2.24--4.08)}} & \shortstack[c]{10.64\\[-1pt]{\scriptsize(6.5--15.5)}} & \shortstack[c]{12.96\\[-1pt]{\scriptsize(7.49--20.95)}}\\
\addlinespace[2pt]
\multicolumn{9}{l}{\textit{Proposed method}}\\
\textbf{LiSTAR} & \shortstack[c]{\textbf{91.33}\\[-1pt]{\scriptsize(86.7--95.3)}} & \shortstack[c]{2.34\\[-1pt]{\scriptsize(1.82--2.82)}} & \shortstack[c]{\textbf{46.51}\\[-1pt]{\scriptsize(42.4--50.4)}} & \shortstack[c]{8.59\\[-1pt]{\scriptsize(7.10--10.57)}} & \shortstack[c]{\textbf{84.09}\\[-1pt]{\scriptsize(78.1--89.7)}} & \shortstack[c]{3.12\\[-1pt]{\scriptsize(2.04--4.36)}} & \shortstack[c]{\textbf{46.63}\\[-1pt]{\scriptsize(41.9--51.6)}} & \shortstack[c]{7.39\\[-1pt]{\scriptsize(5.87--9.20)}}\\
\addlinespace[2pt]
\bottomrule
\end{tabular*}
\end{table*}
\begin{figure*}[p]
\centering
\includegraphics[width=0.97\textwidth]{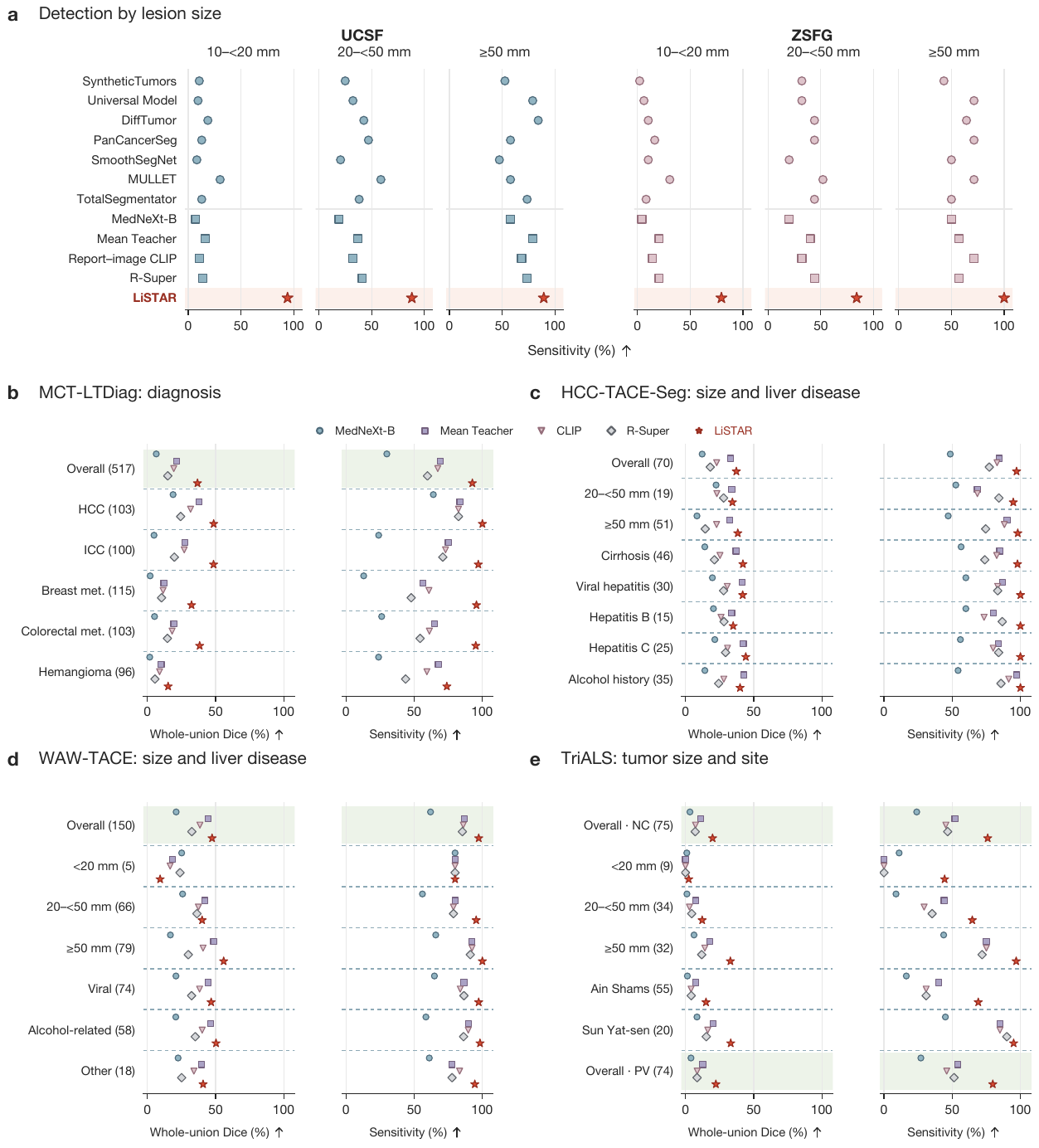}
\caption{Detection across lesion sizes and external cohorts.
(a) Lesion sensitivity by annotated axial diameter (10--$<20$,
20--$<50$, and $\geq50$~mm) on the post-2023 UCSF internal temporal test (86, 68, and 19 lesions) and the external ZSFG hospital test (49, 25, and 14
lesions) for LiSTAR, seven released checkpoints, and four locally trained
MedNeXt-B controls (Table~\ref{tab:final-spatial} additionally reports
fine-tuned MULLET).
(b) MCT-LTDiag performance overall and by tumor diagnosis: HCC, intrahepatic
cholangiocarcinoma (ICC), breast- and colorectal-cancer liver metastases,
and hemangioma.
(c) HCC-TACE-Seg performance on pre-TACE CT, stratified by largest expert
mass-component axial diameter and recorded underlying liver conditions.
The separate necrosis label is excluded; liver-condition groups can overlap.
(d) WAW-TACE performance by tumor size and underlying liver-disease etiology.
(e) TriALS performance by tumor size and acquisition hospital, using noncontrast
(NC) annotations; the overall portal-venous (PV) endpoint is shown separately.
Panels (b--e) compare whole-union Dice and examination-level sensitivity,
with detection defined as $>1\%$ overlap with the supplied tumor union,
and share the method legend.
Size strata in (c--e) use the largest separate reference component's maximum
axial diameter.
Parentheses give examination counts; terracotta stars indicate LiSTAR and
$\uparrow$ indicates higher is better.}
\label{fig:cohort-results}
\end{figure*}

Compared with MULLET, the strongest released baseline on both cohorts, LiSTAR
increased sensitivity by 46.8 percentage points at UCSF and 40.9 points at ZSFG.
All-reference Dice increased by 24.3 and 27.0 points, respectively. MULLET
produced 1.50 and 1.64 false positives per examination at these sites.
Section~\ref{sec:transfer-results} compares synthetic and report-adapted LiSTAR at matched false-positive rates. Fine-tuning
MULLET on the 50 manually contoured 2013--2023 UCSF training examinations
reduced false positives (1.12 and 1.40 per examination) but lowered recall and
Dice on both tests (40.46\% and 34.09\% sensitivity; 19.14\% and 16.26\% Dice),
a pattern consistent with overfitting to a small annotated cohort.
Among the four MedNeXt-B controls trained with the same 50 annotated
examinations, R-Super achieved the highest sensitivity at both hospitals
(31.21\% and 32.95\%), tying Mean Teacher at UCSF. Mean Teacher reached
31.82\% at ZSFG.

\subsection{Small-lesion detection, clinical categories, and diameter agreement}
LiSTAR's sharpest advantage emerged in small 10--$<20$-mm lesions, which
comprise more than half of all eligible findings across UCSF and external ZSFG
(86 and 49 lesions) and govern early HCC surveillance and indeterminate
follow-up (Figure~\ref{fig:cohort-results}a). On 10--$<20$-mm lesions, LiSTAR
achieved 94.2\% sensitivity on post-2023 UCSF and 79.6\% on external ZSFG,
compared with 30.2\% and 30.6\% for MULLET, while local semi-supervised and
report-supervised controls missed roughly four in five small foci (R-Super:
14.0\% and 20.4\%; Mean Teacher: 16.3\% and 20.4\%). High recall extended
across medium (88.2\% and 84.0\% for 20--$<50$~mm) and large lesions (89.5\%
and 100\% for $\geq50$~mm).

Stratifying the 53 UCSF and external ZSFG category-linked lesions
(with the remaining 208 unlinked lesions reaching 88.46\%
pooled LiSTAR sensitivity versus 37.50\% for MULLET) confirms that these
small-lesion gains translate directly to indeterminate surveillance findings.
Across pooled LR-3/4 observations (39 lesions: 30 LR-3 and nine LR-4), LiSTAR
achieved 89.74\% sensitivity and 51.85\% Dice (including 100\% sensitivity on
post-2023 UCSF and 90.00\% pooled sensitivity on LR-3 alone), substantially
outperforming MULLET (66.67\% sensitivity, 30.51\% Dice), Mean Teacher
(61.54\%, 25.92\%), R-Super (48.72\%, 20.19\%), and DiffTumor (25.64\%,
8.37\%). On category-linked LR-5 HCCs (ten lesions), LiSTAR reached 100\%
sensitivity and 68.00\% Dice versus 80.00\% sensitivity for MULLET, Mean
Teacher, and R-Super (treated subset: four lesions, 75.00\% sensitivity).
On the four three-phase post-2023 UCSF examinations lacking noncontrast CT
(11 eligible lesions), LiSTAR maintained 81.82\% sensitivity (versus 91.98\%
across the 46 complete four-phase UCSF examinations), whereas MULLET, Mean
Teacher, and R-Super each dropped to 18.18\% sensitivity when noncontrast CT
was absent.

LiSTAR also achieved the lowest axial diameter MAE among all 13
evaluated configurations on both tests: 8.59~mm on post-2023 UCSF and 7.39~mm on external ZSFG
versus 11.84~mm and 15.05~mm for MULLET (Table~\ref{tab:final-spatial}),
while sizing 158 lesions at UCSF and 74 at ZSFG, compared with 77 and 38 for MULLET
(mean detected-lesion Dice for LiSTAR: 50.9\% and 55.5\%). Qualitative examples across LR-3, LR-4, LR-5, LR-M,
and post-treatment cavities (Figure~\ref{fig:test-lesion-comparison}) show
consistent recovery of subtle sub-2-cm LR-3 nodules missed by released and
semi-supervised baselines alongside delineation of untreated tumors and treated
sites.

\subsection{Report supervision improves synthetic-to-real transfer}
\label{sec:transfer-results}
\begin{figure}[pos=!htbp,abovecap=2pt]
\centering
\includegraphics[width=\columnwidth]{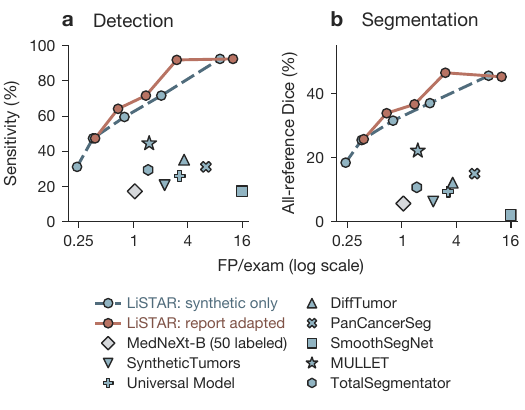}
\caption{Synthetic cold-start transfer and report-guided detector adaptation on the post-2023 UCSF internal temporal test cohort (50 examinations from 2024--2025, 173 eligible lesions $\geq 10$~mm).
Dashed blue and solid terracotta curves trace the synthetic-only and report-adapted lesion detectors across $p_{\mathrm{det}}\in\{0.30, 0.20, 0.15, 0.10, 0.05\}$ using fixed synthetic segmentation ($\tau_{\mathrm{mask}}=0.50$) and detector-confidence selection alone; single markers show supervised MedNeXt-B and seven released baselines under identical matching rules (Table~\ref{tab:final-spatial}).}
\label{fig:synthetic-pretraining-transfer}
\end{figure}

Holding the synthetic segmentation expert fixed isolates both cold-start
transfer from clinical synthesis and the added value of report adaptation across
the post-2023 UCSF internal temporal test and the external ZSFG hospital test
(Figure~\ref{fig:synthetic-pretraining-transfer}). Without seeing any real
lesion labels, synthetic-only LiSTAR already reached 59.5\% sensitivity and
31.6\% Dice at 0.80 false positives per examination on post-2023 UCSF and
53.4\% sensitivity and 32.0\% Dice at 1.28 false positives per examination on
external ZSFG ($p_{\mathrm{det}}\geq0.15$), roughly tripling the sensitivity of single-phase procedural
synthesis (SyntheticTumors: 20.8\% and 17.1\%) and surpassing released MULLET
on both cohorts (44.5\% at 1.50 FP/exam and 43.2\% at 1.64 FP/exam) at lower
false-positive rates.

Adapting the detector with report matches from the 1,000-examination UCSF cohort
raised sensitivity at $p_{\mathrm{det}}\geq0.15$ from 59.5\% to 71.7\% on
post-2023 UCSF (Dice: 31.6\% to 36.7\%; 1.38 FP/exam) and from 53.4\% to
62.5\% on external ZSFG (Dice: 32.0\% to 36.0\%; 2.04 FP/exam), reaching 91.9\%
and 87.5\% sensitivity at $p_{\mathrm{det}}\geq0.10$ (3.02 and 3.68 FP/exam).
Comparing the complete synthetic-only and report-adapted pipelines at a matched
budget of 2.50 false positives per examination confirms consistent end-to-end
gains on both cohorts: report adaptation lifted overall sensitivity from
74.38\% to 89.75\% on post-2023 UCSF and from 64.18\% to 72.86\% on external
ZSFG, including gains on small 10--$<20$-mm lesions from 74.10\% to 91.71\% at
UCSF and from 55.82\% to 64.20\% at external ZSFG (at a stricter 1.50 FP/exam
budget, UCSF rose from 69.30\% to 76.26\% while ZSFG was comparable at 56.05\%
versus 56.53\%).

With the vascular filter and liver margin applied on UCSF, the deployed
checkpoint with the synthetic observation expert achieved 91.33\% sensitivity
and 46.51\% Dice at 2.34 FP/exam. The checkpoint with the adapted observation
expert achieved 90.17\% sensitivity and 45.59\% Dice at 2.24 FP/exam.
Both used the same adapted vessel scores. Only the observation scores
differed among the inputs to the filter.

\subsection{Frozen-model generalization to public cohorts}
Beyond cross-hospital testing at ZSFG, frozen-model inference at a single
operating point generalized across all four public external cohorts and led all
four locally trained controls on every native-union metric
(Figure~\ref{fig:cohort-results}b--e). On MCT-LTDiag
(517 examinations) and HCC-TACE-Seg (70 examinations), LiSTAR achieved 92.65\%
and 97.14\% examination-level sensitivity, 36.70\% and 37.28\% whole-union
Dice, and 52.38\% and 42.68\% annotated-voxel coverage, compared with 69.25\%
and 84.29\% sensitivity (21.30\% and 32.91\% Dice; 24.06\% and 34.30\%
coverage) for Mean Teacher, the strongest local control. On WAW-TACE (150
examinations), LiSTAR reached 97.33\% sensitivity, 47.39\% whole-union Dice, and
58.49\% voxel coverage versus 86.67\%, 44.68\%, and 48.08\% for Mean Teacher
(R-Super: 85.33\% sensitivity, 32.55\% Dice). On TriALS, LiSTAR achieved
76.00\% sensitivity, 19.88\% whole-union Dice, and 27.13\% voxel coverage on the
75-examination noncontrast primary endpoint (versus 52.00\%, 11.05\%, and
9.17\% for Mean Teacher) and 79.73\% sensitivity, 22.29\% Dice, and 37.91\%
coverage on the 74-examination portal-venous secondary endpoint (versus
54.05\%, 12.69\%, and 13.41\% for Mean Teacher).

\subsection{Coverage across tumor types, sizes, liver diseases, and sites}
Across MCT-LTDiag's five diagnostic categories, examination-level sensitivity
remained high across primary malignancies, metastases, and benign lesions,
while contour overlap varied by diagnosis (Figure~\ref{fig:cohort-results}b). Primary liver cancers showed
near-ceiling sensitivity and the highest whole-union Dice, reaching 100\%
sensitivity (48.57\% Dice) in HCC and 97.00\% sensitivity (48.48\% Dice) in
intrahepatic cholangiocarcinoma, followed by colorectal (38.29\% Dice) and breast-cancer
liver metastases (32.35\% Dice), whereas benign hemangioma yielded 73.96\%
sensitivity and 15.18\% Dice.

Subgroup analyses across HCC-TACE-Seg, WAW-TACE, and TriALS further demonstrate
robustness across tumor sizes, chronic liver diseases, and acquisition centers
(Figure~\ref{fig:cohort-results}c--e). On HCC-TACE-Seg, LiSTAR maintained
94.74\% and 98.04\% sensitivity (34.40\% and 38.35\% Dice) for 20--$<50$-mm
(19 examinations) and $\geq50$-mm targets (51 examinations), while achieving
97.83\% sensitivity (42.10\% Dice versus 84.78\% and 37.07\% for Mean Teacher)
in patients with cirrhosis (46 examinations) and 100\% sensitivity across viral
hepatitis (30 examinations, including 15 hepatitis B and 25 hepatitis C) and
alcohol history (35 examinations). On WAW-TACE, sensitivity reached 80.00\%,
95.45\%, and 100\% across $<20$, 20--$<50$, and $\geq50$~mm strata (5, 66, and
79 examinations) and remained consistent across viral (97.30\%, 74
examinations), alcohol-related (98.28\%, 58 examinations), and other liver
disease etiologies (94.44\%, 18 examinations). Finally, on TriALS noncontrast
references, LiSTAR preserved 44.44\% sensitivity on $<20$-mm targets (nine
examinations, where Mean Teacher and R-Super both scored 0.00\%; portal-venous
$<20$~mm: 62.50\% versus 18.75\% and 25.00\%), rose to 64.71\% and 96.88\% at
20--$<50$ and $\geq50$~mm (34 and 32 examinations), and led all controls at
both Ain Shams University (69.09\% versus 40.00\% for Mean Teacher, 55
examinations) and Sun Yat-sen University (95.00\% versus 85.00\%, 20
examinations).

\begin{figure*}[t]
\centering
\includegraphics[width=\textwidth]{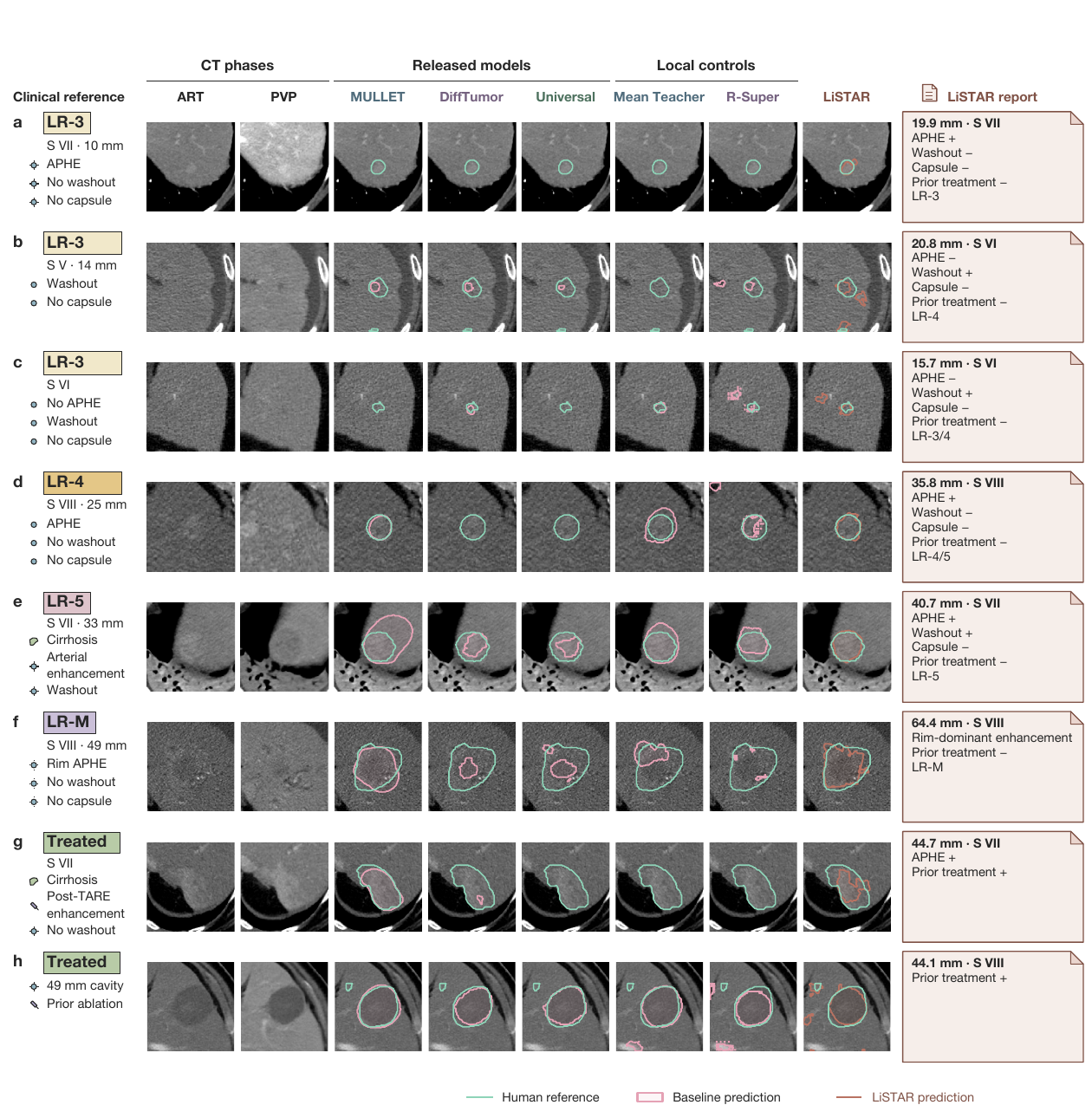}
\caption{Qualitative lesion localization and delineation across post-2023 UCSF internal and external ZSFG test CT.
Rows show (a--c) LR-3, (d) LR-4, (e) LR-5, (f) LR-M, and (g,h) post-treatment observations alongside author-reviewed clinical-reference summaries on the left (cavity diameter in (h) measured from the reference contour).
ART and registered portal-venous (PVP) images precede six model comparisons on the same ART slice ($-100$ to 300~HU). Mint contours denote human references, rose denotes baseline predictions, and terracotta denotes LiSTAR. The right-hand cards present LiSTAR single-examination structured reports with predicted Couinaud segments and axial diameters, binary feature and treatment calls, and rule-derived LI-RADS v2018 categories without prior-scan threshold growth (displaying LR-3/4 in (c) and LR-4/5 in (d) where unassessed prior-scan growth spans two grades, and LR-M in (f) from rim-dominant attenuation in Appendix~\ref{app:rim-enhancement}).}
\label{fig:test-lesion-comparison}
\end{figure*}

\subsection{Enhancement-feature characterization on human-reviewed lesions}
\begin{figure*}[t]
\centering
\includegraphics[width=\textwidth]{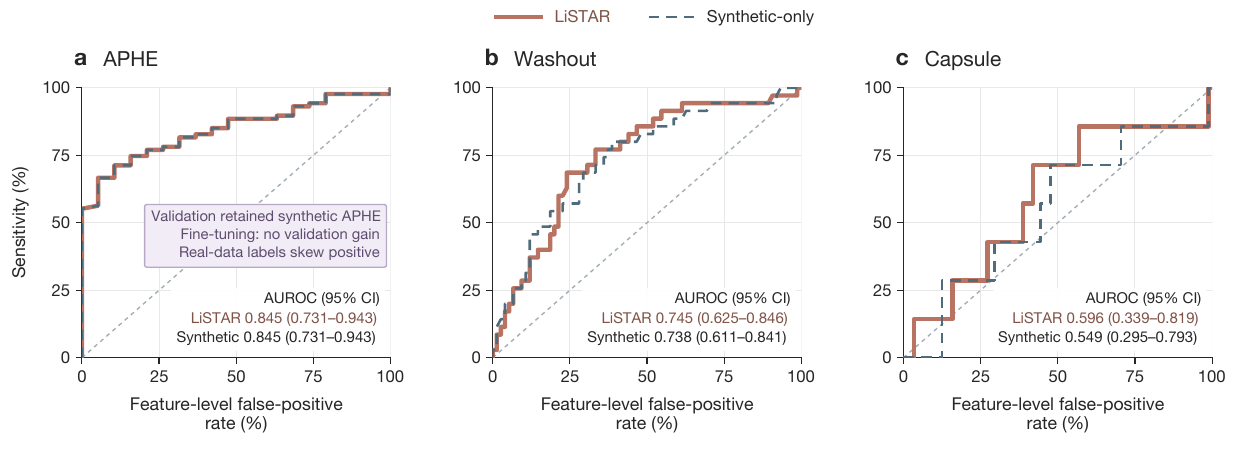}
\caption{Zero-label enhancement-feature discrimination on human-reviewed untreated UCSF test lesions.
ROC curves compare LiSTAR and synthetic-only pretraining across identical candidate crops using original uncalibrated probabilities for (a) APHE (87 positive, 19 negative), (b) washout (35 positive, 75 negative), and (c) enhancing capsule (7 positive, 88 negative); validation selection retained the synthetic APHE expert, so the two APHE curves coincide. AUROCs are shown with 2,000-sample patient-level bootstrap 95\% confidence intervals; feature-level false-positive rate denotes one minus specificity.}
\label{fig:human-feature-comparison}
\end{figure*}

Across the 110 detected untreated lesions (49 examinations) with human
feature review in the post-2023 UCSF test cohort, LiSTAR discriminated APHE
with 0.845 AUROC (95\% CI, 0.731--0.943) and washout with 0.745 AUROC
(95\% CI, 0.625--0.846) without manual feature annotations for training
(Figure~\ref{fig:human-feature-comparison}). Validation-guided expert selection
retained the synthetic-pretrained APHE expert (0.845 AUROC in both arms) and
selected the report-adapted washout and enhancing-capsule experts, increasing
washout AUROC from 0.738 to 0.745 and capsule AUROC from 0.549 to 0.596
(95\% CI, 0.339--0.819; 7 positive and 88 negative lesions).

Combining predicted axial diameters with validation-thresholded APHE, washout,
and capsule calls for single-examination LI-RADS v2018 major-feature
categorization across 70 scored untreated lesions in 46 examinations (without
referencing prior scans for threshold growth or ancillary features) yielded
78.9\% sensitivity for reader-assigned LR-5 observations at 54.9\% LR-3/4
specificity, with 61.4\% binary LR-3/4-versus-LR-5 agreement and 35.7\% exact
three-category agreement (linear-weighted $\kappa=0.177$, versus 64.3\%,
38.6\%, and $\kappa=0.180$ using synthetic-only features; exploratory
APHE-based viability agreement was 40.0\% across the 5 scored LR-TR findings,
comprising 3 viable and 2 nonviable cases).
\section{Discussion}
\label{sec:discussion}
LiSTAR establishes that coupling clinically grounded multiphase synthesis with
selective report supervision can train a high-sensitivity liver CT detector,
segmenter, and feature predictor without manual lesion labels for training.
Trained on 2013--2023 UCSF data and evaluated on a post-2023 UCSF
internal temporal cohort and an independent external hospital cohort at ZSFG,
LiSTAR achieved 88.89\% pooled sensitivity at 2.60 false positives per
examination (91.33\% on post-2023 UCSF and 84.09\% on external ZSFG). Relative to MULLET, LiSTAR
approximately doubled sensitivity and more than doubled all-reference Dice at
both sites, while lowering axial diameter error to 8.59 and 7.39~mm and
discriminating APHE (0.845 AUROC) and washout (0.745 AUROC) on human-reviewed
untreated lesions. The sharpest spatial advantages emerged in 10--$<20$-mm
lesions (94.2\% and 79.6\% sensitivity versus 30.2\% and 30.6\% for MULLET),
category-linked indeterminate LR-3/4 observations (89.74\% versus 66.67\%), and
three-phase scans lacking noncontrast CT (81.82\% versus 18.18\%), directly
addressing the subtle surveillance regimes where released models miss most
findings.
Together with external hospital testing at ZSFG, frozen-model inference across
812 scored examinations spanning MCT-LTDiag, HCC-TACE-Seg, WAW-TACE, and TriALS
establishes generalization across five external cohorts covering primary liver
cancers, metastases, benign lesions, chronic liver disease etiologies,
contrast-limited protocols, and international centers.

The comparative results validate each link of our supervision design. Released
models trained on large public segmentation pools (such as PanCancerSeg and
TotalSegmentator) detected fewer than 17\% of 10--$<20$-mm lesions on post-2023
UCSF and external ZSFG because single-phase portal-venous inputs and
established-tumor cohorts under-represent subtle arterial and indeterminate
findings. Supervised adaptation on a realistic 50-examination hospital budget
likewise proved insufficient from both directions (Table~\ref{tab:final-spatial}):
Mean Teacher and R-Super achieved approximately 31--33\% overall sensitivity and
14--20\% sensitivity on 10--$<20$-mm lesions with access to the additional
1,000 UCSF examinations, while fine-tuning pretrained MULLET on those same
50 contoured examinations reduced false positives at the cost of lower
sensitivity and Dice at both hospitals (sensitivity of 40.46\% and 34.09\% versus 44.51\% and
43.18\%), consistent with overfitting to a narrow manual sample. By contrast,
pairing shared 3D lesion geometry with guideline-driven four-phase rendering
yielded a synthetic-only detector that roughly tripled the sensitivity of single-phase procedural
synthesis (59.5\% versus 20.8\% sensitivity on post-2023 UCSF; 53.4\% versus
17.1\% on external ZSFG) and already surpassed released MULLET on both cohorts
at lower false-positive rates. Resolving report--candidate correspondence over
shared clinical attributes and protecting unresolved territories from negative
gradients improved sensitivity at 2.50 FP/exam on both
post-2023 UCSF (74.38\% to 89.75\%) and external ZSFG (64.18\%
to 72.86\%), extracting supervision from matched reports without
penalizing unmentioned secondary foci.

Representing synthetic instances, parsed report items, and candidate
predictions in the same structured attribute space $(s,g,e,t)$ also connects
whole-liver discovery directly to autonomous structured observation reporting.
Because adaptation relies solely on narrative reports paired with archival
multiphase CT, training covers indeterminate nodules and post-treatment
cavities rarely contoured in public benchmarks while image-only inference emits
per-observation records without text prompts. Selecting among synthetic and adapted versions of the four
report-documented clinical experts further guards clinical predictions
against asymmetric reporting: where routine reports mention APHE mainly when
present, validation retained the balanced synthetic APHE expert (0.845 AUROC)
while adopting report-adapted experts that improved washout and capsule ranking.

The retained synthetic-trained segmentation expert highlights the different
supervision requirements of lesion discovery and boundary delineation. A
reported diameter provides a coarse constraint on lesion extent while leaving
most of the three-dimensional surface unspecified. The value also depends on
the contrast phase, selected slice, imaging plane, and measurement axis, which
are not consistently identified in the report text. LI-RADS recommends measuring
where the margins are clearest, allowing phase and plane to vary across
observations~\citep{acr2018core}. For treated cavities and diffuse or infiltrative
findings, reports may describe residual enhancement or disease distribution
without a discrete diameter, leaving particularly challenging shapes with
little geometric supervision. These properties offer a plausible explanation
for the limited boundary refinement achievable through report adaptation.
Dense synthetic masks provide a complementary source of contour supervision,
while report adaptation expands lesion discovery and clinical characterization.

Several limitations follow from learning on routine clinical reports and
evaluating multiphase CT without manual training labels. First, while LiSTAR
ranks APHE and washout well without manual feature labels, enhancing-capsule
discrimination (0.596 AUROC across seven positive test lesions), thresholded
major-feature category agreement, and five-lesion LR-TR viability assessment
remain limited. This pattern parallels clinical CT interpretation, where
multicenter interreader reliability declines from APHE to washout and capsule
(intraclass correlation 0.65, 0.53, and 0.50) and agrees less with routine
clinical reports than dedicated research reads~\citep{hong2023interreader}, and
where enhancing capsules appear in only 17\% of HCCs on CT versus 44\% on
MRI~\citep{ehman2016lirads}. Learning solely from asymmetric reports that
frequently omit negative or equivocal features, and deriving single-examination
LI-RADS categories without prior-scan threshold growth or ancillary features,
further limits discrete category concordance. Second, protecting unresolved report territories
preserves small-lesion recall at the cost of residual false positives where
reports are silent and occasional within-segment matching ambiguity when
similar foci or vessel mimics coexist. Finally, institutional reporting styles
vary across centers, public cohorts annotate designated target tumors rather
than exhaustive small-lesion inventories, and component-level ablations
alongside prospective reader-assistance studies remain important future steps.

\section{Conclusion}
LiSTAR couples clinically grounded multiphase lesion synthesis with
attribute-guided selective report supervision to learn whole-examination liver
CT detection, segmentation, sizing, and enhancement characterization using a pool of 1,000
report-paired UCSF examinations with zero manual real-lesion
training annotations. Selective report adaptation improves
synthetic-to-real transfer across both post-2023 internal temporal testing and
external ZSFG hospital testing, yielding large gains in overall, 10--$<20$-mm,
and indeterminate LR-3/4 lesion sensitivity, accurate axial diameter
estimation, zero-label APHE and washout discrimination, and strong frozen-model
generalization across four additional public CT cohorts within a unified
image-only architecture for structured observation reporting.

\section*{Acknowledgments}
This work was supported by a Computational Cancer Research Award from the
UCSF Helen Diller Family Comprehensive Cancer Center. We thank the UCSF
Department of Radiology and Biomedical Imaging and the UCSF Center for
High Performance Computing for infrastructure support. We used generative
AI tools to help draft and edit the manuscript, develop code, and prepare
figures.

\appendix
\setcounter{equation}{0}
\renewcommand{\theequation}{\thesection.\arabic{equation}}
\setcounter{table}{0}
\renewcommand{\thetable}{\thesection.\arabic{table}}
\setcounter{figure}{0}
\renewcommand{\thefigure}{\thesection.\arabic{figure}}
\section{Supplementary methods}\label{app:reg}\label{app:synth}
\label{app:method-implementation}
\subsection{Synthetic supervision and physical geometry}
\label{app:synthesis-details}\label{app:image-views}
Each synthetic observation shares a single three-dimensional lesion mask
$M_{\mathrm{lesion}}$ (with nested viable subregion
$M_{\mathrm{viable}}\subseteq M_{\mathrm{lesion}}$ where applicable) across
contrast phases while expressing phase-specific attenuation and internal
texture governed by its clinical specification $z=(s,g,e,t)$ (location,
geometry, enhancement, and treatment). Construction geometry directly defines
exact instance masks and clinical labels, paired with inserted vessel and
parenchyma negative supports so unannotated native liver is not assumed lesion
free. Lesions are inserted into unaffected parenchyma so preexisting benign
foci or treated sites remain distinct from inserted targets, and host-patient
partitioning keeps all synthetic variants of an anatomy within the same split.

During renderer development, GPT-5.4 (OpenAI API) audited four-phase crops for
boundary realism, internal texture, and adherence to the requested clinical
attributes, flagging phase-specific artifacts such as overly regular margins,
uniform internal texture, or implausible cross-phase contrast and suggesting
rule adjustments prior to regeneration, while instance masks remained defined
strictly by construction geometry.

All available CT phases, TotalSegmentator anatomical masks (whole liver,
Couinaud segments, and hepatic vessels~\citep{wasserthal2023totalseg,nicoli2025liverlesions}),
and spatial-support maps $V_i^p\in\{0,1\}^{X\times Y\times Z}$ share a common
physical coordinate frame registered to the native arterial ($\mathrm{ART}$)
reference volume via ANTs SyN (affine initialization plus symmetric
diffeomorphic warping, storing ordered forward and inverse transforms), with
binary phase-presence flags $\pi_i$ distinguishing absent acquisitions from
field-of-view truncation. Candidate crops ($192\times192\times128$) are
extracted in physical space scaled to predicted candidate diameter prior to
network resizing, predictions are mapped back to the native CT grid via exact
inverse transforms, and axial Feret diameters are measured in physical
millimeters.

\paragraph{Network architecture.}
Phase-specific $3\times3\times3$ convolution stems (group normalization and
GELU) feed a shared-weight 3D MedNeXt-B encoder--decoder with channel widths
$32\to64\to128\to256\to512$ and a symmetric decoder back to 32 channels.
Bottleneck phase adapters ($32\to8\to32$) produce phase-adapted spatial maps
for availability-masked gated fusion (Eq.~\ref{eq:gated-fusion}); gating logits
$u_i$ are predicted by a two-layer MLP from spatially pooled phase descriptors
concatenated with $\pi_i$. The examination-level detector operates on an
automatically localized four-phase liver view ($224\times224\times128$) with a
$1\times1\times1$ center-heatmap head and a $3\times3\times3$ positive
3D-extent head. Synthetic detector pretraining uses CenterNet focal heatmap and
$L_1$ 3D-extent losses; the assessment-network backbone is then refined with
binary cross-entropy and soft Dice on exact synthetic masks. The segmentation
expert applies four private phase adapters, gated fusion, and two
$3\times3\times3$ residual refinement blocks. Each classification expert
extracts two tokens per acquired phase (center and context; up to eight tokens
per crop), joins a geometry-conditioned \texttt{CLS} token inside a private
two-layer, four-head Transformer (128-D), and predicts one clinical attribute
while the shared backbone remains frozen.

\subsection{Attribute compatibility and report-label policies}
\label{app:expert-parameters}\label{app:supervision-policies}\label{app:matcher-initialization}
Routine reports are parsed once offline by a schema-constrained LLM
(\texttt{GPT-5-mini} via an institutional HIPAA-compliant API, without image
access), emitting structured items over $(s,g,e,t)$ with per-field support
flags and certainty scores. In Eq.~\ref{eq:compatibility-score}, field-level
signed agreement $\phi_f(r_{ij},c_{ik})\in[-1,1]$ is evaluated strictly on
pairs with joint support $m_{jkf}=m_{jf}^{\mathrm{rep}}m_{kf}^{\mathrm{img}}=1$
and weighted by reliability
$\omega_{jkf}=c_{jf}^{\mathrm{rep}}(1-u_{kf}^{\mathrm{img}})$, where
$c_{jf}^{\mathrm{rep}}\in(0,1]$ denotes report-extraction certainty and
$u_{kf}^{\mathrm{img}}\in[0,1)$ denotes image-feature uncertainty:
\begin{itemize}
\item \textit{Location:} Given reported allowed Couinaud segments
$A_j\subseteq\{1,\dots,8\}$ ($0<|A_j|<8$, prior $\bar a_j=|A_j|/8$) and
candidate segment distribution $\hat s_k$,
$\phi_{\mathrm{location}}=2\bigl(\sum_{u\in A_j}\hat s_{ku}-\bar a_j\bigr)$.
\item \textit{Size interval:} Given reported diameter interval $[a_j,b_j]$ and
predicted candidate axial diameter $d_k>0$ (with underestimation omitted when a
crop is flagged as truncated at the field-of-view boundary), let
$\Delta_{jk}=[\log(a_j/d_k)]_+ + [\log(d_k/b_j)]_+$ with log tolerance
$\sigma_{\mathrm{size}}=\log(1.5)$; then
$\phi_{\mathrm{size}}=2\exp\!\bigl(-0.5(\Delta_{jk}/\sigma_{\mathrm{size}})^2\bigr)-1$.
\item \textit{Binary clinical attributes:} For each binary attribute $f$
(APHE, washout, capsule, and treatment) with reported polarity
$y_{jf}\in\{0,1\}$ and predicted probability $p_{kf}$,
$\phi_f=2\bigl(y_{jf}p_{kf}+(1-y_{jf})(1-p_{kf})\bigr)-1$.
\end{itemize}
\noindent Compatibility families (location, size, enhancement averaged over
available APHE/washout/capsule terms, and treatment) use equal prespecified
unit weights $\alpha_f=1$ with zero learned matcher parameters. The unassigned
score uses a candidate-count-adjusted baseline
$s_{j,\varnothing}=s_0+\tau\log\max(n_j,1)$ ($s_0=-0.5$, $\tau=0.1$) over the
$n_j$ candidates sharing at least one supported attribute with report item $j$,
giving the candidate set and the unassigned state equal prior mass before
evidence. Eq.~\ref{eq:partial-correspondence} is solved globally via dual
L-BFGS-B with nonnegative candidate capacity multipliers. Accepted proposals
passing native intrahepatic image-support and deep portal-venous vessel checks
define supported lesions ($\Omega_i^{+}$, weighted by $q_k$) and supported
report-size intervals, whereas unmatched candidate boxes, grouped items, and
unresolved report segment territories enter unresolved regions
($\Omega_i^{\mathrm{prot}}$) and are masked out of background losses.

For unmatched treated findings, a cross-phase appearance fallback checks
persistent hypo- or hyperattenuating cavities against surrounding parenchyma
and noncontrast CT within anatomical support, capping total fallback weight at
$q_{\max}$ per report item. When a reported finding has absent or weak detector
proposals, automatic recovery evaluates candidate locations within the reported
segment using the frozen assessment network, accepting locations with
$p_{\mathrm{obs}}>0.5$ that satisfy report compatibility, spatial support, and
treatment-appearance rules.

\subsection{Assessment-network objectives}
The deployed segmentation expert retains its synthetic-trained lesion and
vessel parameters. Clinical adaptation updates each active clinical-feature expert $h$
independently while holding the shared backbone and all other experts fixed. For
candidate $k$ and attribute $h$, known report labels transfer the soft target
\begin{equation}
\tilde y_{kh}=\frac{\sum_{j:\,m_{jh}^{\mathrm{rep}}=1} q_{jk}y_{jh}}
{\sum_{j:\,m_{jh}^{\mathrm{rep}}=1} q_{jk}},
\end{equation}
with zero loss for unknown attributes and unassigned mass. Each step samples
four crops without replacement across shuffled passes (one real positive, one
real negative, one synthetic positive, and one synthetic negative). With logit
$\ell_m$, binary target $y_m\in\{0,1\}$, and weight $w_m$ (equal to matched
confidence mass for report-linked crops and 1 for anatomical vessel/background
and synthetic crops), the per-expert objective is
\begin{equation}
 \mathcal L_h=0.25\sum_{m=1}^{4}
 w_m\,\mathrm{BCE}(\ell_m,y_m).
\end{equation}

\subsection{Detector objectives}
Let $p_v=\sigma(\ell_v)$ denote the adapting detector probability and
$\ell_v^0$ ($p_v^0=\sigma(\ell_v^0)$) the detached synthetic-detector logit.
Over $N_+$ accepted centers $c_k\in\Omega_i^{+}$ with match weights $q_k$,
positive focal supervision is
\begin{equation}
 \mathcal L_{\mathrm{center}}=
 \frac{1}{\max(N_+,1)}\sum_{k=1}^{N_+}
 q_k(1-p_{c_k})^2[-\log p_{c_k}].
\end{equation}
\noindent Within accepted proposal boxes $\Omega_i^{\mathrm{ret}}$ whose
initial synthetic peak confidence is at least 0.5, the retention loss
$\mathcal L_{\mathrm{retain}}$ penalizes downward logit decay
$[\ell_v^0-\ell_v]_+$ via a confidence-weighted one-sided SmoothL1 loss across
voxels with $p_v^0\ge 0.1$.

Within $\Omega_i^{-}=\Omega_{i,\mathrm{in}}^{-}\cup\Omega_{i,\mathrm{out}}^{-}$
(strictly excluding $\Omega_i^{+}\cup\Omega_i^{\mathrm{prot}}$), intrahepatic
background $\Omega_{i,\mathrm{in}}^{-}$ comprises anatomically verified vessel
negatives together with unprotected liver voxels satisfying
$p_v^0<\tau_{\mathrm{bg}}$ and lying more than $m_{\mathrm{bg}}$ outside all
initial proposal boxes; extrahepatic background $\Omega_{i,\mathrm{out}}^{-}$
lies more than $m_{\mathrm{bg}}$ outside the liver in examinations without
documented tumor in vein. Each compartment $c\in\{\mathrm{in},\mathrm{out}\}$
($N_c$ voxels) incurs voxel-mean zero-target binary cross-entropy
($\mathcal L_{\mathrm{in}}$, $\mathcal L_{\mathrm{out}}$), an intrahepatic
upward logit-drift SmoothL1 penalty $\mathcal L_{\mathrm{drift}}$ on
$\delta_v=[\ell_v-\ell_v^0]_+$, and a top-tail penalty over the largest
$K_c=\lceil\rho N_c\rceil$ upward shifts:
\begin{equation}
 \mathcal L_{\mathrm{tail},c}=
 \frac{1}{K_c}\sum_{v\in\operatorname{TopK}_c(\delta,K_c)}\delta_v,
 \qquad N_c>0,
\end{equation}
\noindent combined as
\begin{equation}
\begin{split}
\mathcal L_{\mathrm{bg}}={}&\lambda_{\mathrm{in}}\mathcal L_{\mathrm{in}}
 +\lambda_{\mathrm{out}}\mathcal L_{\mathrm{out}}\\
 &+\lambda_{\mathrm{drift}}\mathcal L_{\mathrm{drift}}
 +\lambda_{\mathrm{tail}}\bigl(\mathcal L_{\mathrm{tail,in}}
             +\mathcal L_{\mathrm{tail,out}}\bigr).
\end{split}
\label{eq:broad-background}
\end{equation}
\noindent For predicted maximum physical axial box diameter $d_k$ and supported
report interval $[a_k,b_k]$, the extent loss $\mathcal L_{\mathrm{extent}}$
averages
\begin{equation}
 q_k\,\operatorname{SmoothL1}\!\left(
 \left|\log\frac{d_k}{\operatorname{clip}(d_k,a_k,b_k)}\right|,0\right)
\end{equation}
\noindent across accepted centers with size support, forming the complete
real-data objective in Eq.~\ref{eq:detector-adaptation}.

\subsection{Optimization and validation selection}
The lesion detector and the assessment network adapt separately from synthetic
initializers using fixed supervision targets and fixed loss weights
(Section~\ref{sec:implementation}), interleaved with synthetic replay batches
that supervise exact construction centers, extents, and surrounding liver
background. Targeted synthetic replay combines original synthetic constructions
with renders matched to training-report attribute distributions and local
surrounding-liver background supervision.

On the 348-examination (165-patient) validation cohort, candidate crops are
assigned to the Couinaud segment at their rounded native center and paired with
report observations having exact segment agreement and relative diameter
difference at most 1.0. Primary selection uses unambiguous one-to-one
candidate--report pairs (supplemented by a secondary minimum-size-error
maximum-cardinality matching) and selects between synthetic and adapted experts
by minimizing the mean of positive-class and negative-class binary
cross-entropies (retaining the synthetic expert on numerical ties), accompanied
by AUROC, average precision, Brier score, and 2,000-sample patient-cluster
bootstrap 95\% confidence intervals.

\subsection{Dataset and method scope in Table~\ref{tab:clinical-scope}}
\label{app:scope-details}
Table~\ref{tab:clinical-scope} summarizes documented clinical spectra, model
outputs, and manual real-lesion training requirements across representative
liver CT datasets and methods. Benign coverage includes cysts, hemangiomas, and
focal nodular hyperplasia; LR-3/4 denotes explicit indeterminate-observation
reporting; and Treated denotes post-treatment site coverage (a dash indicates
not separately reported). Dataset task checkmarks indicate label-supported
benchmarks, whereas method checkmarks indicate predicted outputs; Single and
Multi denote single-phase versus joint multiphase CT inputs (LiSTAR accommodates
missing phases).

Among datasets, TriALS spans HCC, intrahepatic cholangiocarcinoma (ICC),
metastases, and benign lesions for portal-venous and noncontrast detection and
segmentation without subtype labels \citep{elbatel2026trials}. HCC-TACE-Seg
pairs pre- and post-TACE scans with response assessments and pre-treatment
tumor masks \citep{moawad2023hcctace}, WAW-TACE provides baseline multiphase
HCC masks with clinical outcomes and LI-RADS categories \citep{waw2024}, and
MCT-LTDiag provides four-phase masks across five tumor diagnoses with
enhancement and morphology attributes \citep{wu2026mct}.

Among liver-focused methods, MULLET segments malignant tumors, hemangiomas, and
cysts across untreated cohorts \citep{wu2023mullet,sun2026mullet} (reporting
histologic/diagnostic groups rather than a separate LR-3/4 subgroup). LiLNet
detects and classifies six lesion types from manually labeled boxes
\citep{lilnet2024}. DLF+HF predicts HCC diagnosis and major LI-RADS features
(APHE, washout, and capsule) from supplied lesion masks and radiologist feature
labels \citep{sarfati2025features}, and FM-guided SSL performs single-phase
semi-supervised tumor segmentation on LiTS \citep{jiang2026foundation,bilic2023lits}.
Among synthetic, report-supervised, and general-purpose 3D models, DiffTumor
trains single-phase tumor diffusion models from manually contoured real seed
tumors for downstream segmentation \citep{chen2024difftumor}, and R-Super
combines a manually contoured real-lesion seed cohort with report-derived
count-and-size Ball losses for single-phase lesion detection and segmentation
\citep{rsuper2025,bassi2026reportsupervision}. PASTA performs single-phase
pan-tumor segmentation, scan-level screening, and structured attribute
prediction using synthetic and real lesion annotations \citep{lei2026pasta},
while VoxTell segments volumetric targets from inference-time text prompts
rather than predicting clinical attributes \citep{rokuss2026voxtell}.

Manual lesion-label columns record whether real-lesion spatial annotations
(masks or boxes) or radiologist imaging-feature labels are required during
pretraining or adaptation (N/A for datasets; None and None (0) denote zero
manual real-lesion annotations required).

\subsection{Cohort selection and reference scope}\label{app:evaluation}
All UCSF cohorts (2013--2023 development/validation and post-2023 internal
temporal test) and the external ZSFG hospital cohort (2018--2026) were randomly
sampled from multiphase CT examinations identified by the LI-RADS report
search, without conditioning on lesion subtype, tumor size, or model
output. Within the 2013--2023 UCSF pool, development and validation cohorts
were partitioned at the patient level. All pretraining, report adaptation,
clinical-feature expert selection, and local control training used 2013--2023 UCSF scans
exclusively. The UCSF temporal split separates examinations by acquisition
date and allows longitudinal follow-up of returning patients. ZSFG provides
the external hospital test cohort.

Board-certified abdominal radiologists delineated or reviewed exhaustive 3D
reference contours covering every visible focal liver lesion across 50 post-2023
UCSF examinations (180 lesions) and 25 external ZSFG examinations (89 lesions),
rather than only the two to three index observations typically itemized in
routine clinical reports. Contours drawn on non-arterial series were mapped to
the native arterial grid via affine nearest-neighbor interpolation while
preserving multi-part instance identities. UCSF serves as the post-2023 internal temporal test cohort and ZSFG
as the external hospital test cohort; primary lesion-level evaluations
(Table~\ref{tab:final-spatial}) score the 173 UCSF and 88 ZSFG lesions with
axial mask diameter $\geq10$~mm. Across the public external cohorts, excluded
examinations lacked an arterial phase or valid native reference masks (35 in
HCC-TACE-Seg, 14 in WAW-TACE, five in TriALS primary noncontrast, and six in
TriALS secondary portal-venous).

At inference, released MULLET runs on complete volumes resampled to native
in-plane spacing and 5-mm slice spacing with its published normalization and
postprocessing. The four locally trained MedNeXt-B controls share the same
automatic four-phase liver-view input stack and TotalSegmentator anatomy
preprocessing as LiSTAR's liver localization, then decode masks at probability
strictly above 0.5 on the native arterial grid; supervised MedNeXt-B uses its
validation-selected checkpoint (step 2,800, also used to initialize Mean
Teacher). Single-phase baselines receive their documented contrast phase,
with absent multiphase channels handled by each model's native missing-phase
convention rather than phase duplication. Table~\ref{tab:training-supervision}
summarizes these matched inputs, selection budgets, and postprocessing rules.

\begin{table*}[tb]
\centering\scriptsize
\setlength{\tabcolsep}{3.5pt}
\caption{Matched multiphase inputs, supervision, checkpoint selection, and
inference postprocessing for local controls. The four MedNeXt-B local controls
share the same four-phase automatic liver-view stack, anatomy preprocessing, and
$>0.5$ native-arterial decoding; they differ only in the additional training
signal and the validation-selected checkpoint. The training set comprises 50 examinations containing 166 contoured regions,
counted as 26-connected components of the manual masks. Training and control
validation examinations are separate from the evaluation cohorts.}
\label{tab:training-supervision}
\begin{tabular*}{\textwidth}{@{\extracolsep{\fill}}p{.15\textwidth}p{.17\textwidth}p{.16\textwidth}p{.24\textwidth}p{.18\textwidth}@{}}
\toprule
Method & Multiphase input & Real spatial supervision & Selection / extra training & Inference postprocessing\\
\midrule
LiSTAR & Four-phase CT; automatic liver view and candidate crops & None (synthetic labels only) & 1,000 report-paired examinations; validation expert selection & Fixed detector, observation/vessel, and 10-mm liver-margin operating point\\
MedNeXt-B (supervised) & Shared four-phase automatic liver view & 50 mask-labeled examinations & Five validation examinations; selected at step 2,800 & Probability $>0.5$ on native arterial grid\\
MedNeXt-B Mean Teacher & Same shared liver view & Same 50 examinations & Same five validation examinations; +1,000 unlabeled; initialized from supervised checkpoint; selected at step 5,000 & Same $>0.5$ arterial decoding\\
MedNeXt-B report--image CLIP & Same shared liver view & Same 50 examinations & Same five validation examinations; +1,000 report-paired examinations & Same $>0.5$ arterial decoding\\
MedNeXt-B R-Super & Same shared liver view & Same 50 examinations & Same five validation examinations; +1,000 report-paired examinations; selected at step 800 & Same $>0.5$ arterial decoding\\
MULLET (fine-tuned) & Documented MULLET multiphase inputs & Same 50 examinations & Four separate validation examinations & Released MULLET resampling, normalization, and postprocessing\\
Released models & Documented phase inputs & Original source supervision & Released weights & Published preprocessing and postprocessing\\
\bottomrule
\end{tabular*}
\end{table*}

\subsection{Spatial matching and diameter measurement}\label{app:spatial-scoring}
Clinical-feature expert selection used the separate 348-examination validation cohort
(Section~\ref{sec:exp-data}). Section~\ref{sec:implementation} specifies the operating points for
the hospital and public cohorts. On UCSF and ZSFG, we apply identical native-grid
matching and scoring rules to all methods.

Predicted regions are defined as 26-connected components on the native CT grid.
All components remain eligible for matching, including small predictions
intersecting a larger reference lesion. One-to-one bipartite assignment first
maximizes the number of matched eligible references ($\geq10$~mm, requiring
strictly more than 1\% reference-voxel overlap) and then maximizes total
reference-overlap fraction. Remaining predictions that overlap more than 1\% of
any annotated subcentimeter lesion are excluded from false-positive counts;
other unmatched predictions count as false positives when their axial diameter
exceeds 10~mm.

All-reference Dice compares each eligible reference against its assigned
component (assigning zero to missed lesions). Diameter MAE averages
the absolute difference in maximum axial voxel-cell-boundary Feret diameter
between each detected reference and the unclipped union of all predicted
components intersecting that reference. The detector-transfer curves
(Figure~\ref{fig:synthetic-pretraining-transfer}) apply the identical 173 UCSF
eligible references and $>10$-mm false-positive rule.

\subsection{Whole-liver margin filter}\label{app:liver-margin}
Whole-liver masks for the UCSF and ZSFG operating point were generated on native
arterial-phase CTs using TotalSegmentator 2.12.0 (\texttt{total} task,
\texttt{fast=False}), standardizing array orientation prior to segmentation and
mapping masks back to native coordinates. Each predicted whole-liver mask was expanded
outward by 10~mm in physical Euclidean distance. After the fixed detector and
vascular filters (Section~\ref{sec:implementation}), predicted candidate
masks intersecting this expanded liver region were retained in full without
boundary clipping and united on the native grid for component scoring.

\subsection{Anatomical localization and structured-report assembly}
\label{app:structured-report}
Each retained lesion is represented by an observation identifier, native-space
mask, Couinaud segment, physical axial diameter, detector confidence, and
assessment probabilities for observation presence, vessel, treatment, APHE,
washout, and enhancing capsule. The observation identifier connects the image
overlay, measurements, and report entry.

\begin{figure*}[p]
\centering
\includegraphics[width=.92\textwidth]{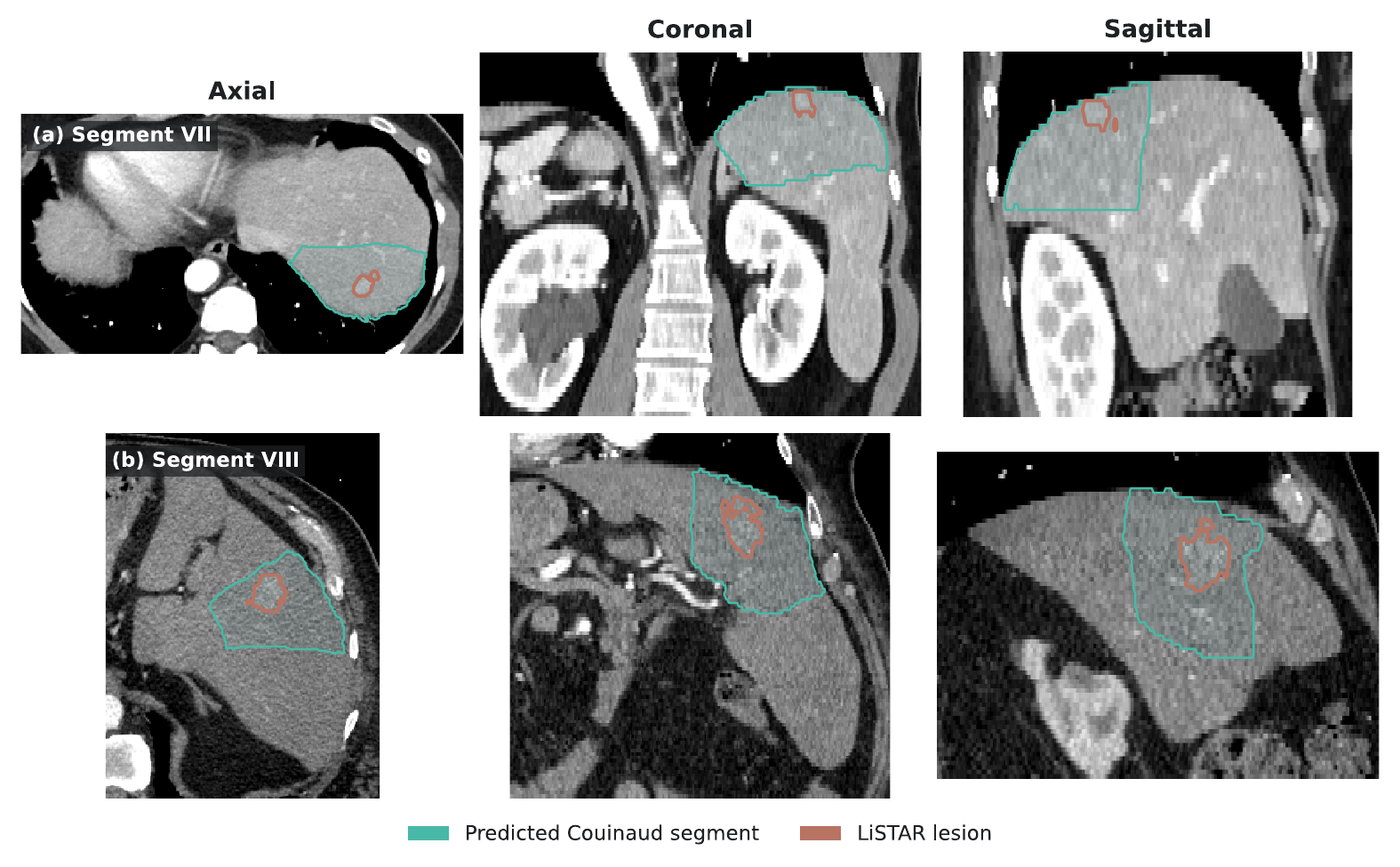}
\caption{Anatomical localization for structured reporting. Axial, coronal, and sagittal views show the segment VII and segment VIII examples from Figure~\ref{fig:test-lesion-comparison}a,d. Mint shading identifies the predicted Couinaud territory; terracotta contours show the LiSTAR lesion. Segment assignment uses the largest three-dimensional overlap between the lesion and anatomical territory masks.}
\label{fig:couinaud-context}
\end{figure*}

\begin{figure*}[p]
\centering
\includegraphics[width=.92\textwidth]{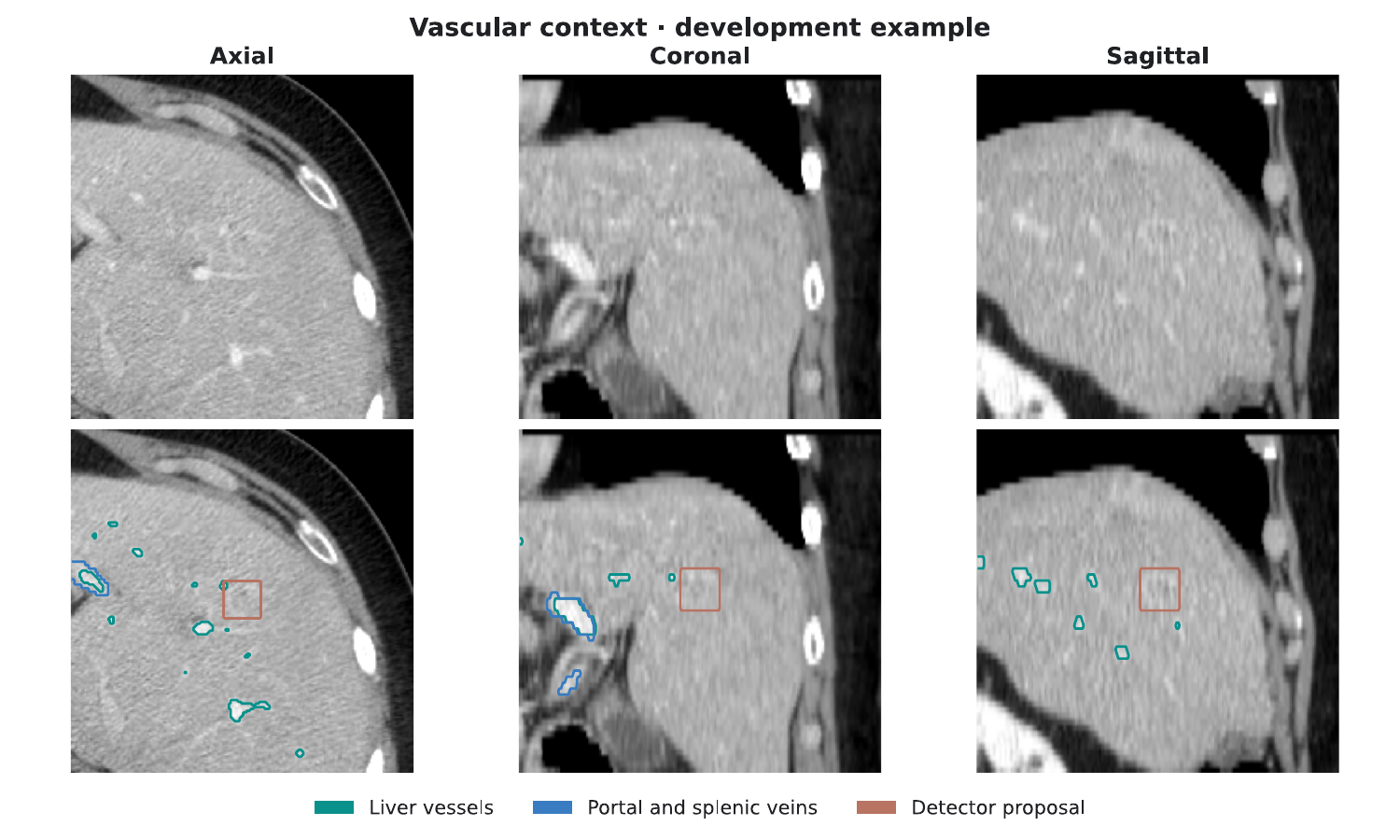}
\caption{Vascular context for candidate review. Portal-venous CT views of a development example are shown without overlays above and with anatomical context below. Teal outlines indicate liver vessels, blue outlines indicate portal and splenic veins, and the terracotta box identifies the detector proposal. The vessel masks expose the candidate's relationship to nearby vascular structures for review.}
\label{fig:vessel-context}
\end{figure*}

TotalSegmentator anatomical masks~\citep{wasserthal2023totalseg} supply the
Couinaud territories and vessel context. The predicted segment is assigned by
the largest three-dimensional
overlap between the lesion mask and the eight anatomical segment masks on the
native CT grid. A lesion spanning several territories is labeled by its
dominant segment. Vessel masks provide complementary spatial context for
reviewing vascular candidates. Concordant lesion and vessel scores trigger a
vascular-review flag; an LR-TIV assessment requires enhancing soft tissue
within a vein. Figures~\ref{fig:couinaud-context} and~\ref{fig:vessel-context}
illustrate segment assignment and vascular context in orthogonal views.

A deterministic template renders each record as a lesion-level Findings entry:
observation identifier, diameter in millimeters, Couinaud segment, enhancement
features, and treatment status. Feature probabilities are converted into
present or absent calls at fixed thresholds, with the original scores retained
in the structured record. Features requiring unavailable phases are marked
unassessable. The feature thresholds and treatment inputs used for category
agreement and qualitative display are specified in
Section~\ref{sec:exp-exam}.

For untreated observations, measured diameter and enhancement calls enter the
LI-RADS v2018 major-feature table~\citep{acr2018core} to form a
single-examination category summary. Treated observations receive a
treatment-specific summary. Examination-level assembly concatenates the lesion
entries into Findings and their assessment summaries into Impression,
preserving observation identifiers throughout. Each statement therefore remains
traceable to an individual mask, measurement, or feature prediction. The
rim-dominant enhancement measurement used in the LR-M example is described
below.

\subsection{Rim-dominant enhancement measurement}
\label{app:rim-enhancement}
For the LR-M example in Figure~\ref{fig:test-lesion-comparison}f, we measured
arterial attenuation on the axial slice with the largest predicted lesion area.
Enclosed interior gaps were filled for sampling while retaining the outer
boundary. A 3-mm inner peripheral band defined the rim. The core comprised
voxels at least 6~mm from the boundary and at least half the maximum interior
depth. Adjacent liver was sampled within a 5--15-mm outer annulus, restricted
to the liver mask eroded by 5~mm and excluding a 3-mm margin around all predicted
lesions. Each sampling region required at least 20~mm$^2$ of valid image support.
Median arterial attenuation was 60~HU in the rim, 35~HU in the core, and 43~HU
in adjacent liver, yielding rim-to-core and rim-to-liver differences of 25 and
17~HU, respectively. These measurements, together with visual assessment of
the peripheral pattern and adjacent-liver sampling region, supported the
report phrase ``rim-dominant enhancement.''

\FloatBarrier
\bibliographystyle{cas-model2-names}
\bibliography{references}

\end{document}